\documentclass[11pt]{article}
\usepackage[preprint]{acl}
\usepackage{times}
\usepackage{latexsym}
\usepackage[T1]{fontenc}
\usepackage[utf8]{inputenc}
\usepackage{microtype}
\usepackage{inconsolata}
\usepackage{amsmath,amssymb,amsthm}
\usepackage{booktabs,multirow,array,colortbl}
\usepackage{xcolor}
\usepackage{graphicx}
\usepackage{tikz}
\usetikzlibrary{positioning,arrows.meta,decorations.pathreplacing,shapes.geometric,patterns}
\usepackage{pgfplots}
\pgfplotsset{compat=1.18}
\usepgfplotslibrary{fillbetween}
\definecolor{swDec}{HTML}{2B6CDE}
\definecolor{swSpec}{HTML}{F2780C}
\definecolor{swWide}{HTML}{24A148}
\definecolor{swZero}{HTML}{009C9C}
\definecolor{swGate}{HTML}{7B4FD6}
\definecolor{swTool}{HTML}{6E6E6E}

\newcommand{\figfont}{\fontsize{7}{8.2}\selectfont\sffamily}
\newcommand{\figsmall}{\fontsize{6}{7}\selectfont\sffamily}
\newcommand{\fighead}{\fontsize{8}{9.4}\selectfont\sffamily\bfseries}
\usepackage{algorithm}
\usepackage[noend]{algpseudocode}
\algnewcommand{\IfThen}[2]{\State\algorithmicif\ #1\ \algorithmicthen\ #2}
\usepackage{cleveref}
\crefname{line}{line}{lines}

\newtheorem{definition}{Definition}
\newtheorem{proposition}{Proposition}
\newcommand{\swan}{\textsc{Swan}}
\newcommand{\spork}{\textsc{Spork}}
\newcommand{\obs}{\mathrm{obs}}
\newcommand{\fetch}{\mathrm{fetch}}
\newcommand{\cover}{\sqsubseteq}

\title{Speculate Wide, Answer Narrow:\\Lossless Speculative Tool Execution for Reasoning Agents}
\author{
Zihe Song$^{1}$\quad
Wenting Zhao$^{2}$\quad
Ye Liu$^{2}$\quad
Yuanjie Zhu$^{1}$\quad
Weizhi Zhang$^{1}$\quad
Liangwei Yang$^{2}$\\
\textbf{Henry Peng Zou$^{1}$\quad
Yibo Wang$^{1}$\quad
Yuqing Liu$^{1}$\quad
Ke Xu$^{3}$\quad
Shanghao Li$^{1}$\quad
Philip S. Yu$^{1}$}\\[4pt]
$^{1}$University of Illinois Chicago\quad
$^{2}$Salesforce Research\quad
$^{3}$The University of Hong Kong\\
\texttt{zsong29@uic.edu}}
\date{}

\begin{document}
\maketitle

\begin{abstract}
Reasoning agents alternate between reasoning and tool execution, but each tool call adds waiting time to the agent's critical path.
Speculative tool execution reduces this latency by predicting and executing calls during reasoning.
Existing methods require predictions to match the eventual calls exactly.
Early predictions leave more time to hide tool latency but often miss the final arguments, while accurate predictions arrive too late to save much time.
Our key insight is that a wider tool result can serve a narrower call exactly, even when the predicted arguments differ.
We present \mbox{\textbf{S}peculate \textbf{W}ide, \textbf{A}nswer \textbf{N}arrow}, a lossless speculative tool-execution framework.
\swan{} combines early probing, budget-aware region widening, and cross-turn result pooling.
It serves calls through provable containment, preserving serial-equivalent observations and guaranteeing dominance over exact-match speculation on the same probes.
We evaluate \swan{} on SWE-bench Verified, BIRD-Bigscale, and GAIA-Text-103 with Qwen3-8B and Qwen3-4B.
With Qwen3-8B, \swan{} hides 85.7\%, 29.5\%, and 67.2\% of serial tool time, respectively, compared with 55.2\%, 10.8\%, and 37.5\% for \spork{}.
Across both model sizes, \swan{} hides 1.5--3.4 times as much tool time as \spork{}.
On SWE-bench Verified, it achieves 70\% of the attainable end-to-end latency reduction.
\end{abstract}

\section{Introduction}
\label{sec:intro}

\looseness=-1
Reasoning agents solve complex tasks by alternating between model reasoning and tool execution \citep{yao2023react,schick2023toolformer}.
In a standard agent loop, these two stages are sequential.
The model must finish reasoning and issue a tool call before execution begins, and it cannot continue until the tool returns its observation.
This introduces waiting time in tasks such as software repair \citep{yang2024sweagent,wang2025openhands}, database querying, and web research \citep{mialon2024gaia}.
Slow operations, including test suites, large database queries, and page rendering, extend the agent's critical path.
As model inference becomes faster through techniques such as speculative decoding \citep{leviathan2023fast,chen2023accelerating,song2026specmem}, tool execution accounts for a growing fraction of end-to-end latency.
Reducing this waiting time is therefore increasingly important for efficient agentic inference.

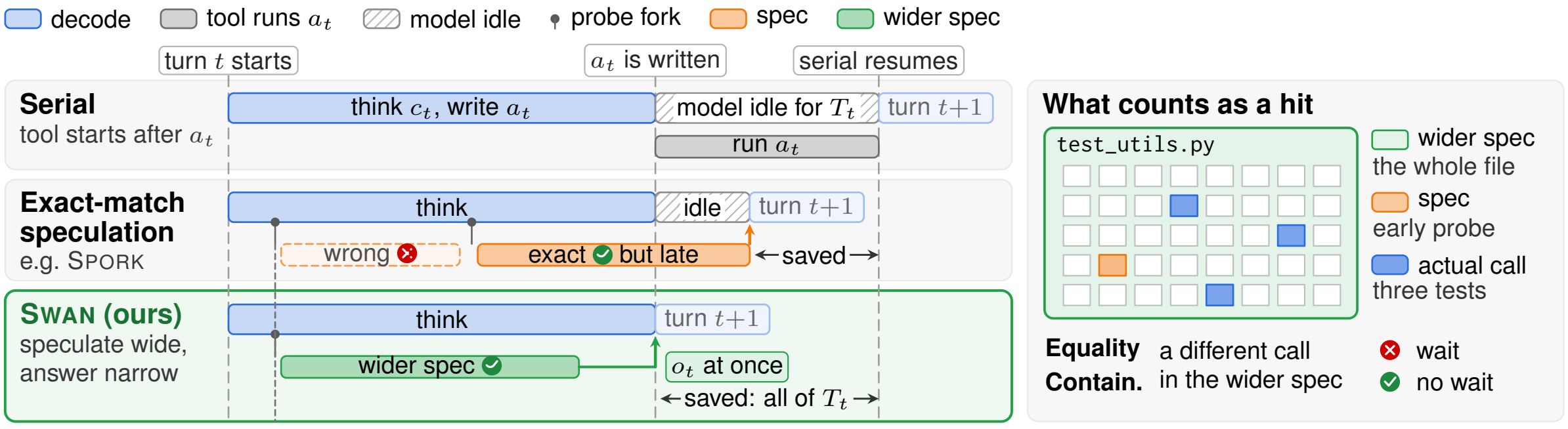
\begin{figure*}[t]
\centering
\begin{tikzpicture}[x=1cm,y=1cm,font=\figfont,>={Stealth[length=3.2pt,width=3pt]},line cap=round,line join=round]
  \tikzset{
    band/.style={rounded corners=3pt,fill=black!3,draw=black!9,line width=0.4pt},
    bandus/.style={rounded corners=3pt,fill=swWide!7,draw=swWide,line width=0.75pt},
    pname/.style={anchor=north west,inner sep=0pt,font=\fighead,align=left},
    psub/.style={anchor=north west,inner sep=0pt,text=black!78,align=left},
    bar/.style={rounded corners=1.5pt,line width=0.5pt},
    dec/.style={bar,fill=swDec!26,draw=swDec},
    next/.style={bar,fill=swDec!7,draw=swDec!45},
    idle/.style={bar,preaction={fill=white},pattern=north east lines,pattern color=black!28,draw=black!45},
    run/.style={bar,fill=swTool!30,draw=swTool},
    spec/.style={bar,fill=swSpec!40,draw=swSpec},
    specx/.style={bar,fill=swSpec!7,draw=swSpec!75,dash pattern=on 2pt off 1.2pt},
    wide/.style={bar,fill=swWide!38,draw=swWide},
    zero/.style={bar,fill=swZero!30,draw=swZero},
    exact/.style={bar,fill=swDec!62,draw=swDec},
    fork/.style={draw=black!60,line width=0.5pt},
    fdot/.style={circle,fill=black!65,inner sep=0pt,minimum size=2.6pt},
    tmark/.style={draw=black!38,densely dashed,line width=0.5pt},
    mlbl/.style={rounded corners=1.5pt,draw=black!30,fill=white,inner sep=1.6pt,text=black!85},
    lbl/.style={inner sep=0.6pt},
    tag/.style={inner sep=1pt,rounded corners=1pt},
    saved/.style={<->,draw=black!80,line width=0.55pt},
    sw/.style={minimum width=0.36cm,minimum height=0.19cm,inner sep=0pt,rounded corners=1pt,line width=0.5pt},
    leg/.style={inner sep=0pt,anchor=west},
    cell/.style={draw=black!25,fill=white,line width=0.4pt},
  }
  \def\figok{\tikz[baseline=-0.6ex]{\fill[swWide!85!black] (0,0) circle (0.78ex);
    \draw[white,line width=0.6pt] (-0.40ex,0.02ex) -- (-0.10ex,-0.30ex) -- (0.42ex,0.34ex);}}
  \def\figno{\tikz[baseline=-0.6ex]{\fill[red!80!black] (0,0) circle (0.78ex);
    \draw[white,line width=0.6pt] (-0.32ex,-0.32ex) -- (0.32ex,0.32ex) (-0.32ex,0.32ex) -- (0.32ex,-0.32ex);}}
  \def\ts{2.25}
  \def\tw{6.55}
  \def\tx{7.50}
  \def\te{8.80}
  \def\nL{1.15}
  \def\kA{2.72}
  \def\kB{4.70}
  \def\xR{10.14}
  \node[sw,dec] (l1) at (0.18,0) {};
  \node[leg,right=2.5pt of l1] (t1) {decode};
  \node[sw,run,right=8pt of t1] (l2) {};
  \node[leg,right=2.5pt of l2] (t2) {tool runs $a_t$};
  \node[sw,idle,right=8pt of t2] (l3) {};
  \node[leg,right=2.5pt of l3] (t3) {model idle};
  \node[fdot,right=8pt of t3] (l4) {};
  \draw[fork] (l4.center) -- ++(0,-0.10);
  \node[leg,right=3pt of l4] (t4) {probe fork};
  \node[sw,spec,right=8pt of t4] (l5) {};
  \node[leg,right=2.5pt of l5] (t5) {spec};
  \node[sw,wide,right=8pt of t5] (l6) {};
  \node[leg,right=2.5pt of l6] (t6) {wider spec};
  \draw[band]   (0,-0.62) rectangle (\xR,-1.52);
  \draw[band]   (0,-1.62) rectangle (\xR,-2.64);
  \draw[bandus] (0,-2.74) rectangle (\xR,-4.06);
  \foreach \x in {\ts,\tw,\te} \draw[tmark] (\x,-0.40) -- (\x,-4.06);
  \node[mlbl] at (\ts,-0.42) {turn $t$ starts};
  \node[mlbl] at (\tw,-0.42) {$a_t$ is written};
  \node[mlbl] at (\te,-0.42) {serial resumes};
  \node[pname] at (0.14,-0.74) {Serial};
  \node[psub]  at (0.14,-1.06) {tool starts after $a_t$};
  \draw[dec]  (\ts,-0.75) rectangle (\tw,-1.05) node[midway,lbl] {think $c_t$, write $a_t$};
  \draw[idle] (\tw,-0.75) rectangle (\te,-1.05);
  \node[tag,fill=white] at ({(\tw+\te)/2},-0.90) {model idle for $T_t$};
  \draw[next] (\te,-0.75) rectangle ({\te+\nL},-1.05) node[midway,lbl,text=black!60] {turn $t{+}1$};
  \draw[run]  (\tw,-1.18) rectangle (\te,-1.40) node[midway,lbl] {run $a_t$};
  \node[pname] at (0.14,-1.74) {Exact-match\\[-1pt]speculation};
  \node[psub]  at (0.14,-2.33) {e.g.\ \spork{}};
  \draw[dec]  (\ts,-1.75) rectangle (\tw,-2.05) node[midway,lbl] {think};
  \draw[idle] (\tw,-1.75) rectangle (\tx,-2.05);
  \node[tag,fill=white] at ({(\tw+\tx)/2},-1.90) {idle};
  \draw[next] (\tx,-1.75) rectangle ({\tx+\nL},-2.05) node[midway,lbl,text=black!60] {turn $t{+}1$};
  \foreach \k in {\kA,\kB} {\draw[fork] (\k,-2.05) -- (\k,-2.27); \node[fdot] at (\k,-2.05) {};}
  \draw[specx] ({\kA+0.06},-2.27) rectangle ({\kB-0.12},-2.49) node[midway,lbl,text=black!70] {wrong \figno{}};
  \draw[spec]  ({\kB+0.06},-2.27) rectangle (\tx,-2.49) node[midway,lbl] {exact \figok{} but late};
  \draw[->,swSpec,line width=0.85pt] (\tx,-2.27) -- (\tx,-2.07);
  \draw[saved] ({\tx+0.05},-2.38) -- (\te,-2.38);
  \node[tag,fill=black!3] at ({(\tx+\te)/2},-2.38) {saved};
  \node[pname,text=swWide!70!black] at (0.14,-2.86) {\swan{} (ours)};
  \node[psub]  at (0.14,-3.18) {speculate wide,\\answer narrow};
  \draw[dec]  (\ts,-2.88) rectangle (\tw,-3.18) node[midway,lbl] {think};
  \draw[next] (\tw,-2.88) rectangle ({\tw+\nL},-3.18) node[midway,lbl,text=black!60] {turn $t{+}1$};
  \draw[fork] (\kA,-3.18) -- (\kA,-3.40); \node[fdot] at (\kA,-3.18) {};
  \draw[black!55,line width=0.5pt,dash pattern=on 1.6pt off 1.2pt] (\kA,-2.27) -- (\kA,-4.06);
  \draw[wide] ({\kA+0.06},-3.40) rectangle (5.78,-3.62) node[midway,lbl] {wider spec \figok{}};
  \draw[swWide,line width=0.75pt] (5.78,-3.51) -- (\tw,-3.51);
  \draw[->,swWide,line width=0.85pt] (\tw,-3.51) -- (\tw,-3.20);
  \node[anchor=west,rounded corners=1.5pt,draw=swWide,fill=swWide!14,inner sep=1.4pt] at ({\tw+0.10},-3.51) {$o_t$ at once};
  \draw[saved] ({\tw+0.05},-3.83) -- (\te,-3.83);
  \node[tag,fill=swWide!7] at ({(\tw+\te)/2},-3.83) {saved: all of $T_t$};
  \draw[band] (10.30,-0.62) rectangle (15.70,-4.06);
  \node[pname] at (10.44,-0.74) {What counts as a hit};
  \draw[rounded corners=2.5pt,fill=swWide!12,draw=swWide,line width=0.7pt] (10.47,-1.10) rectangle (13.62,-3.02);
  \node[anchor=north west,inner sep=0pt] at (10.58,-1.17) {\texttt{test\_utils.py}};
  \foreach \i in {0,...,7} \foreach \j in {0,...,4}
    \draw[cell] ({10.66+\i*0.36},{-1.48-\j*0.30}) rectangle ++(0.27,-0.21);
  \foreach \i/\j in {1/3}
    \draw[draw=swSpec,fill=swSpec!50,line width=0.5pt] ({10.66+\i*0.36},{-1.48-\j*0.30}) rectangle ++(0.27,-0.21);
  \foreach \i/\j in {3/1,6/2,4/4}
    \draw[draw=swDec,fill=swDec!62,line width=0.5pt] ({10.66+\i*0.36},{-1.48-\j*0.30}) rectangle ++(0.27,-0.21);
  \node[sw,draw=swWide,fill=swWide!12] (k0) at (13.95,-1.22) {};
  \node[leg,right=2.5pt of k0] {wider spec};
  \node[anchor=north west,inner sep=0pt,text=black!80] at (13.77,-1.38) {the whole file};
  \node[sw,spec] (k1) at (13.95,-1.85) {};
  \node[leg,right=2.5pt of k1] {spec};
  \node[anchor=north west,inner sep=0pt,text=black!80] at (13.77,-2.01) {early probe};
  \node[sw,exact] (k2) at (13.95,-2.48) {};
  \node[leg,right=2.5pt of k2] {actual call};
  \node[anchor=north west,inner sep=0pt,text=black!80] at (13.77,-2.64) {three tests};
  \foreach \y/\h/\c/\m/\o in {-3.34/Equality/a different call/\figno/wait,-3.66/Contain./in the wider spec/\figok/no wait} {
    \node[leg,font=\figfont\bfseries] at (10.47,\y) {\h};
    \node[leg] at (11.62,\y) {\c};
    \node[inner sep=0pt] at (13.95,\y) {\m};
    \node[leg] at (14.21,\y) {\o};}
\end{tikzpicture}
\caption{\textbf{One agent turn under three tool-execution strategies.}
\emph{Serial} execution waits until the agent issues its call $a_t$.
\emph{Exact-match speculation} executes predicted calls during reasoning, but only identical calls can reuse their results.
\swan{} starts from early predictions and prefetches wider regions that contain possible calls.
When $a_t$ is issued, \swan{} derives its exact observation from a covering result, hiding tool latency even when the original prediction differs from $a_t$.
Right: a prediction of one test is widened to its file, allowing the result to serve other tests in that file.}
\label{fig:overview}
\end{figure*}

Speculative tool execution addresses this problem by predicting and executing tool calls while the agent is still reasoning \citep{bai2026spork,specactions2025,paste2026,chen2026aospec,ji2026speculate}.
The prefetched result can eliminate the subsequent wait if the prediction matches the actual call.
However, existing approaches typically rely on exact matching between predicted and issued calls.
This creates a trade-off between prediction accuracy and execution lead time.
Early predictions leave more time to hide tool latency, but the agent may not yet have determined the exact arguments.
Later predictions are more accurate, but offer less time for execution (\cref{fig:overview}).
For example, on BIRD-Bigscale, predictions made at the first reasoning token match the eventual SQL call on only 22\% of turns.
Exact-match accuracy reaches 95\% only near the end of reasoning, when little time remains for overlap (\cref{fig:tradeoff}).

Our key observation is that many slow tool calls admit a natural \emph{containment relation}.
A test file contains its individual tests, a database relation can support queries with more restrictive predicates, and a collection of retrieved pages can contain the page an agent later visits.
When a prefetched result covers the eventual call, the exact requested observation can be derived without executing that call again.
This makes exact prediction unnecessary.
Moreover, many tools incur substantial fixed costs from process initialization, data loading, or page rendering, making wider execution practical within a bounded cost.
On BIRD-Bigscale, a budgeted region predicted at the first reasoning token contains the eventual call on 51\% of turns, compared with 22\% under exact matching (\cref{fig:tradeoff}).
Region containment therefore allows early, imprecise predictions to remain useful for latency hiding.

We introduce \swan{} (\textbf{S}peculate \textbf{W}ide, \textbf{A}nswer \textbf{N}arrow), a framework for lossless speculative tool execution.
\swan{} separates the region prefetched during reasoning from the exact call eventually issued by the agent.
To \emph{speculate wide}, it probes the agent at multiple points along its reasoning and generates additional predictions from task context and previous observations.
It expands these predictions into wider regions under tool-specific cost budgets and retains the results in pools that persist across turns.
To \emph{answer narrow}, it identifies a valid pooled region containing the issued call and derives the requested observation from that region.
Pool entries are invalidated when relevant environment state changes.
This design preserves the observations of serial execution while allowing speculative results to serve calls beyond their original predictions.
It also retains the exact predicted call as a candidate, guaranteeing dominance over exact-match speculation on the same probes.

Our contributions are summarized as follows:
\begin{itemize}\setlength\itemsep{0pt}
    \item We introduce \swan{}, which replaces exact tool-call matching with provable region containment. We establish losslessness and dominance guarantees over exact-match speculation.

    \item We develop a tool-agnostic runtime that combines early speculation, budget-aware region widening, and cross-turn result pooling. Lightweight tool-specific contracts support test execution, SQL queries, and rendered web pages.

    \item We evaluate \swan{} on SWE-bench Verified, BIRD-Bigscale, and GAIA-Text-103 using Qwen3-8B and Qwen3-4B. A lockstep protocol ensures identical agent transcripts and task performance across methods. \swan{} hides 1.5--3.4 times as much tool time as \spork{} across all benchmarks and both model sizes. On SWE-bench Verified, it achieves 70\% of the attainable end-to-end latency reduction.
\end{itemize}

\section{Preliminaries}
\label{sec:setting}

\paragraph{Self-Speculative Probing.}
\spork{} \citep{bai2026spork} predicts tool calls by
forking probes from the agent's partial reasoning.
Each probe closes the thinking and generates a
predicted call $\hat a$ while the agent continues decoding.
A prefetched result is served only if $\hat a=a_t$,
where $a_t$ is the eventual call.
To hide more tool latency, speculation should begin
as early as possible, leaving more time for the
prefetched tool to finish before $a_t$ is issued.
Yet early predictions are less likely to match the
eventual call exactly.

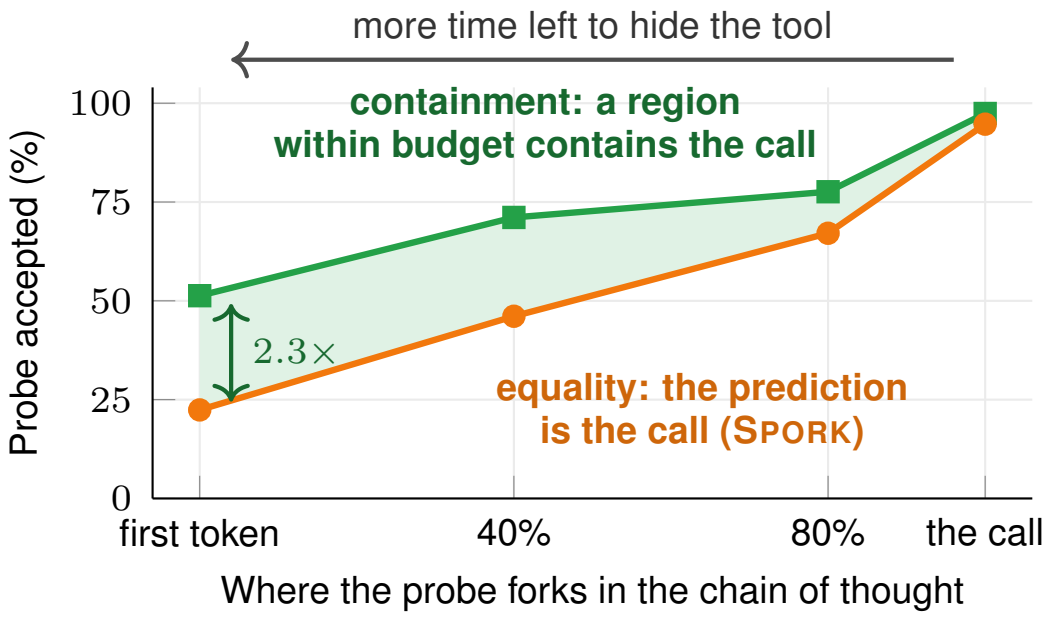
\begin{figure}[t]
\centering
\begin{tikzpicture}[font=\figfont]
\begin{axis}[
  width=7.4cm, height=4.3cm,
  xmin=-6, xmax=106, ymin=0, ymax=104,
  xtick={0,40,80,100}, xticklabels={first token,40\%,80\%,the call},
  ytick={0,25,50,75,100},
  xlabel={Where the probe forks in the chain of thought}, ylabel={Probe accepted (\%)},
  xlabel style={yshift=2pt}, ylabel style={yshift=-3pt},
  tick label style={font=\figfont}, label style={font=\figfont},
  axis lines*=left, grid=major, grid style={black!8}, clip=false]
\addplot[name path=cont, swWide, very thick, mark=square*, mark size=1.6pt] coordinates {(0,51.3)(40,71.1)(80,77.6)(100,97.4)};
\addplot[name path=eq, swSpec, very thick, mark=*, mark size=1.6pt] coordinates {(0,22.4)(40,46.1)(80,67.1)(100,94.7)};
\addplot[swWide!14] fill between[of=cont and eq];
\node[anchor=south, text=swWide!65!black, font=\figfont\bfseries, align=center] at (axis cs:44,79) {containment: a region\\within budget contains the call};
\node[anchor=north, text=swSpec!85!black, font=\figfont\bfseries, align=center] at (axis cs:64,37) {equality: the prediction\\is the call (\spork{})};
\draw[<->, swWide!65!black, thick] (axis cs:4,24.5) -- (axis cs:4,49.2) node[midway, right, font=\figfont\bfseries]{$2.3\times$};
\draw[->, black!70, thick] (axis cs:96,111) -- node[above, font=\figfont, text=black!80]{more time left to hide the tool} (axis cs:4,111);
\end{axis}
\end{tikzpicture}
\caption{\textbf{Containment makes early speculation more effective.}
Earlier probes have more time to hide tool latency but
are less likely to predict the exact call.
On 76 BIRD-Bigscale query turns, containment increases
first-token probe acceptance 2.3$\times$,
enabling earlier tool execution.}
\label{fig:tradeoff}
\end{figure}

\paragraph{Probe Timing and Coverage.}
\Cref{fig:tradeoff} evaluates predictions at different
points along the agent's reasoning.
A probe's exact-match coverage measures whether its
predicted call equals the eventual call.
Containment coverage instead measures whether a
budgeted region covers that call.
At the first reasoning token, exact matching covers
22\% of calls, while containment covers 51\%.
This difference motivates the region-based speculation
and serving mechanism introduced next.

\section{Method}
\label{sec:method}

\begin{figure*}[t]
\centering
\begin{tikzpicture}[x=1cm,y=1cm,font=\figfont,>={Stealth[length=3.4pt,width=3.2pt]},line cap=round,line join=round]
  \tikzset{
    every node/.style={text=black!88},
    agent/.style={rounded corners=4pt,line width=0.7pt},
    pan/.style={rounded corners=3pt,fill=white,draw=black!22,line width=0.5pt},
    aname/.style={anchor=west,inner sep=0pt,font=\fighead},
    ptitle/.style={anchor=west,inner sep=0pt,font=\fighead},
    num/.style={circle,fill=#1,inner sep=0pt,minimum size=9pt,font=\figfont\bfseries,text=white},
    rulebox/.style={rounded corners=2pt,fill=black!4,draw=black!16,line width=0.5pt},
    rule/.style={anchor=north west,inner sep=0pt,align=left,text width=#1,execute at begin node={\hyphenpenalty=10000\exhyphenpenalty=10000}},
    code/.style={anchor=west,inner sep=0pt,font=\figtt},
    lab/.style={anchor=west,inner sep=0pt},
    rlab/.style={anchor=east,inner sep=0pt},
    box/.style={rounded corners=2pt,line width=0.6pt},
    tag/.style={rounded corners=1.5pt,inner sep=1.6pt,fill=#1,text=white,font=\figfont\bfseries,anchor=east},
    tick/.style={circle,fill=#1,inner sep=0pt,minimum size=3.2pt},
    flow/.style={->,line width=0.8pt,draw=#1},
    link/.style={->,line width=0.7pt,draw=#1},
  }
  \def\figtt{\fontsize{7}{8.2}\selectfont\ttfamily}
  \def\ok{\tikz[baseline=-0.6ex]{\fill[swWide!85!black] (0,0) circle (0.78ex);
    \draw[white,line width=0.6pt] (-0.40ex,0.02ex) -- (-0.10ex,-0.30ex) -- (0.42ex,0.34ex);}}
  \def\no{\tikz[baseline=-0.6ex]{\fill[red!80!black] (0,0) circle (0.78ex);
    \draw[white,line width=0.6pt] (-0.32ex,-0.32ex) -- (0.32ex,0.32ex) (-0.32ex,0.32ex) -- (0.32ex,-0.32ex);}}
  \useasboundingbox (-0.02,0.02) rectangle (15.82,-6.18);
  \draw[agent,fill=swDec!6,draw=swDec!65] (0,0) rectangle (15.80,-1.06);
  \node[aname,text=swDec!75!black] at (0.14,-0.32) {Target agent};
  \node[lab] at (0.14,-0.68) {turn $t$};
  \draw[box,fill=swDec!20,draw=swDec] (2.55,-0.14) rectangle (11.95,-0.64);
  \node[inner sep=0pt,text=swDec!75!black] at (8.24,-0.39) {thinks $c_t$};
  \foreach \x/\k in {3.54/200,4.48/400,6.36/800,10.12/{1{,}600}} {
    \node[tick=black!65] at (\x,-0.64) {};
    \node[anchor=north,inner sep=0pt] at (\x,-0.72) {\k};}
  \node[tick=swSpec] at (2.60,-0.64) {};
  \node[anchor=north west,inner sep=0pt,text=swSpec!80!black] at (2.68,-0.72) {$k{=}0$};
  \draw[box,fill=swDec!62,draw=swDec] (12.00,-0.14) rectangle (12.62,-0.64);
  \node[inner sep=0pt,text=white] at (12.31,-0.39) {$a_t$};
  \draw[box,fill=swDec!62,draw=swDec] (12.66,-0.14) rectangle (13.28,-0.64);
  \node[inner sep=0pt,text=white] at (12.97,-0.39) {$o_t$};
  \draw[box,fill=swDec!7,draw=swDec!45] (13.32,-0.14) rectangle (15.68,-0.64);
  \node[inner sep=0pt,text=black!60] at (14.50,-0.39) {turn $t{+}1$};
  \draw[flow=swSpec] (2.60,-0.68) -- (2.60,-1.64);
  \node[lab,text=swSpec!80!black] at (2.70,-1.22) {fork};
  \draw[flow=swDec] (12.31,-0.68) -- (12.31,-1.64);
  \draw[flow=swDec] (12.97,-1.64) -- (12.97,-0.68);
  \draw[agent,fill=swWide!6,draw=swWide!65] (0,-1.38) rectangle (15.80,-6.16);
  \node[aname,text=swWide!65!black] at (0.14,-1.70) {\swan{} runtime};
  \node[lab] at (0.14,-2.04) {share context};
  \draw[box,fill=swSpec!40,draw=swSpec] (2.60,-1.64) rectangle (3.24,-2.14);
  \node[num=swSpec] at (2.92,-1.89) {1};
  \node[num=swWide!80!black] at (3.46,-1.89) {2};
  \draw[box,fill=swWide!38,draw=swWide] (3.68,-1.64) rectangle (8.40,-2.14);
  \node[num=swWide!80!black] at (3.86,-1.89) {3};
  \node[lab] at (4.06,-1.89) {prefetch $w_1$};
  \node[rlab] at (8.30,-1.89) {6\,s};
  \draw[swWide,line width=1.3pt] (8.40,-1.89) -- (12.20,-1.89);
  \draw[swWide,line width=1.3pt,->] (13.16,-1.89) -- (15.66,-1.89);
  \node[anchor=south,inner sep=2pt,text=swWide!60!black] at (10.30,-1.89) {hidden under thinking};
  \node[anchor=south west,inner sep=2pt,text=swWide!60!black] at (13.22,-1.89) {pooled for later};
  \draw[box,fill=swDec!22,draw=swDec] (12.20,-1.64) rectangle (13.16,-2.14);
  \node[num=swDec] at (12.38,-1.89) {4};
  \node[lab] at (12.54,-1.89) {serve};
  \foreach \a/\b/\t in {0.12/3.02/{Probe at grid points $k{\in}G$},3.14/6.49/{Widest rung within budget $B$},6.61/10.31/{Kept until a write hits footprint $\phi$},10.43/15.68/{Derive $o_t{=}\pi(a_t,m)$, exact as serial output}} {
    \draw[rulebox] (\a,-5.40) rectangle (\b,-6.04);
    \node[inner sep=0pt,align=center,text width={(\b-\a-0.04)*1cm}] at ({(\a+\b)/2},-5.72) {\t};}
  \begin{scope}[yshift=-0.30cm]
  \foreach \a/\b/\n/\c/\t in {0.12/3.02/1/swSpec/Predict,3.14/6.49/2/swWide!80!black/Widen,6.61/10.31/3/swWide!80!black/Prefetch,10.43/15.68/4/swDec/Serve} {
    \draw[pan] (\a,-2.22) rectangle (\b,-4.98);
    \node[num=\c] at ({\a+0.26},-2.44) {\n};
    \node[ptitle] at ({\a+0.48},-2.44) {\t};}
  \draw[box,fill=white,draw=swSpec] (0.22,-2.66) rectangle (2.92,-4.02);
  \node[lab,text=swSpec!80!black] at (0.32,-2.84) {probe at $k{=}0$};
  \fill[swWide!16] (0.27,-3.02) rectangle (2.87,-3.56);
  \fill[swSpec!18] (0.27,-3.60) rectangle (2.87,-3.92);
  \node[code] at (0.34,-3.15) {run\_tests};
  \node[code] at (0.34,-3.42) {test\_utils.py};
  \node[code] at (0.34,-3.76) {::test\_join};
  \node[rlab,text=swWide!65!black] at (2.82,-3.29) {sure};
  \node[rlab,text=swSpec!80!black] at (2.82,-3.76) {unsure};
  \draw[box,fill=white,draw=swZero] (0.22,-4.14) rectangle (2.92,-4.86);
  \node[lab,text=swZero!75!black] at (0.32,-4.32) {context spec};
  \node[lab] at (0.32,-4.62) {last test command};
  \draw[box,fill=black!3,draw=black!45,dash pattern=on 2pt off 1.2pt] (3.24,-2.66) rectangle (6.39,-4.12);
  \node[lab] at (3.32,-2.84) {$w_2$ test directory};
  \node[rlab] at (6.31,-2.84) {\no};
  \draw[box,fill=swWide!16,draw=swWide,line width=1.1pt] (3.36,-3.08) rectangle (6.27,-4.00);
  \node[lab] at (3.44,-3.29) {$w_1$ {\figtt test\_utils.py}};
  \node[rlab] at (6.19,-3.29) {\ok};
  \draw[box,fill=swSpec!22,draw=swSpec] (3.48,-3.58) rectangle (6.15,-3.94);
  \node[lab] at (3.56,-3.76) {$w_0$ {\figtt ::test\_join}};
  \draw[link=swWide] (2.92,-3.29) -- (3.36,-3.29);
  \draw[link=swSpec] (2.92,-3.76) -- (3.48,-3.76);
  \fill[swWide!12] (3.30,-4.46) rectangle (5.383,-4.66);
  \draw[black!55,line width=0.5pt] (3.30,-4.56) -- (6.30,-4.56);
  \draw[swGate,line width=0.9pt,dash pattern=on 2pt off 1.2pt] (5.383,-4.40) -- (5.383,-4.72);
  \node[anchor=south,inner sep=1pt,text=swGate!80!black] at (5.383,-4.40) {$B{=}10$\,s};
  \node[circle,fill=swSpec,inner sep=0pt,minimum size=4.6pt] at (3.555,-4.56) {};
  \node[circle,fill=swWide,draw=swWide!60!black,inner sep=0pt,minimum size=5.6pt] at (5.014,-4.56) {};
  \node[circle,fill=black!45,inner sep=0pt,minimum size=4.6pt] at (6.047,-4.56) {};
  \node[anchor=north,inner sep=0pt,text=swSpec!80!black] at (3.555,-4.70) {0.8\,s};
  \node[anchor=north,inner sep=0pt,text=swWide!60!black] at (5.014,-4.70) {6\,s};
  \node[anchor=north,inner sep=0pt,text=black!65] at (6.047,-4.70) {25\,s};
  \draw[box,fill=white,draw=swWide,line width=0.9pt] (6.71,-2.66) rectangle (10.21,-4.86);
  \node[lab] at (6.81,-2.84) {pool $P$};
  \draw[box,fill=swWide!30,draw=swWide] (6.81,-3.04) rectangle (10.11,-3.56);
  \node[code] at (6.89,-3.17) {test\_utils.py};
  \node[lab] at (6.89,-3.42) {probed this turn};
  \node[tag=swWide!85!black] at (10.03,-3.30) {ready};
  \draw[box,fill=swZero!26,draw=swZero] (6.81,-3.66) rectangle (10.11,-4.18);
  \node[lab] at (6.89,-3.92) {previously executed tests};
  \node[tag=swZero!85!black] at (10.03,-3.92) {ready};
  \draw[box,fill=white,draw=black!40,dash pattern=on 2pt off 1.2pt] (6.81,-4.28) rectangle (10.11,-4.80);
  \node[code,text=black!55] (io) at (6.89,-4.41) {test\_io.py};
  \draw[black!55,line width=0.5pt] (io.west) -- (io.east);
  \node[lab,text=black!65] at (6.89,-4.66) {$\phi$ changed};
  \node[tag=swGate!85!black] at (10.03,-4.54) {dropped};
  \draw[link=swWide] (6.27,-3.29) -- (6.81,-3.29);
  \node[lab,text=swDec!75!black] at (10.53,-2.84) {$a_t$ runs contained tests};
  \draw[box,fill=white,draw=swWide,line width=1.1pt] (10.53,-3.02) rectangle (12.73,-4.86);
  \node[lab] at (10.63,-3.19) {$w_1$ from $P$};
  \foreach \y in {-3.46,-4.00,-4.27} \fill[swDec!20] (10.58,{\y+0.13}) rectangle (12.68,{\y-0.13});
  \node[code] at (10.63,-3.46) {::test\_cut\ \ PASS};
  \node[code,text=swSpec!85!black] at (10.63,-3.73) {::test\_join PASS};
  \node[code] at (10.63,-4.00) {::test\_pad\ \ FAIL};
  \node[code] at (10.63,-4.27) {::test\_trim PASS};
  \node[lab,text=black!65] at (10.63,-4.56) {\dots\ 40 tests in all};
  \draw[link=swWide] (10.21,-3.29) -- (10.53,-3.29);
  \fill[swDec] (12.79,-3.73) -- (13.01,-3.73) -- (13.01,-3.62) -- (13.19,-3.86) -- (13.01,-4.10) -- (13.01,-3.99) -- (12.79,-3.99) -- cycle;
  \node[inner sep=0pt,text=white] at (12.92,-3.86) {$\pi$};
  \draw[box,fill=swDec!10,draw=swDec,line width=0.9pt] (13.25,-2.94) rectangle (15.58,-4.43);
  \node[lab] at (13.35,-3.11) {$o_t$, exact as};
  \node[lab] at (13.35,-3.38) {serial output};
  \node[code] at (13.35,-3.73) {::test\_cut\ \ PASS};
  \node[code] at (13.35,-4.00) {::test\_pad\ \ FAIL};
  \node[code] at (13.35,-4.27) {::test\_trim PASS};
  \end{scope}
\end{tikzpicture}
\caption{\textbf{\swan{} serves a call its probe did not predict.} A turn-start probe forks at $k{=}0$ and predicts \texttt{::test\_join}. It is sure of the file but not of the test~(1). The width rule picks the whole file $w_1$, the widest rung within budget $B$~(2). Its prefetch finishes under the thinking~(3). The agent then runs three contained tests, and \swan{} derives $o_t$ from $w_1$, exact as serial output~(4). Steps 1--3 speculate wide and step 4 answers narrow.}
\label{fig:method}
\end{figure*}
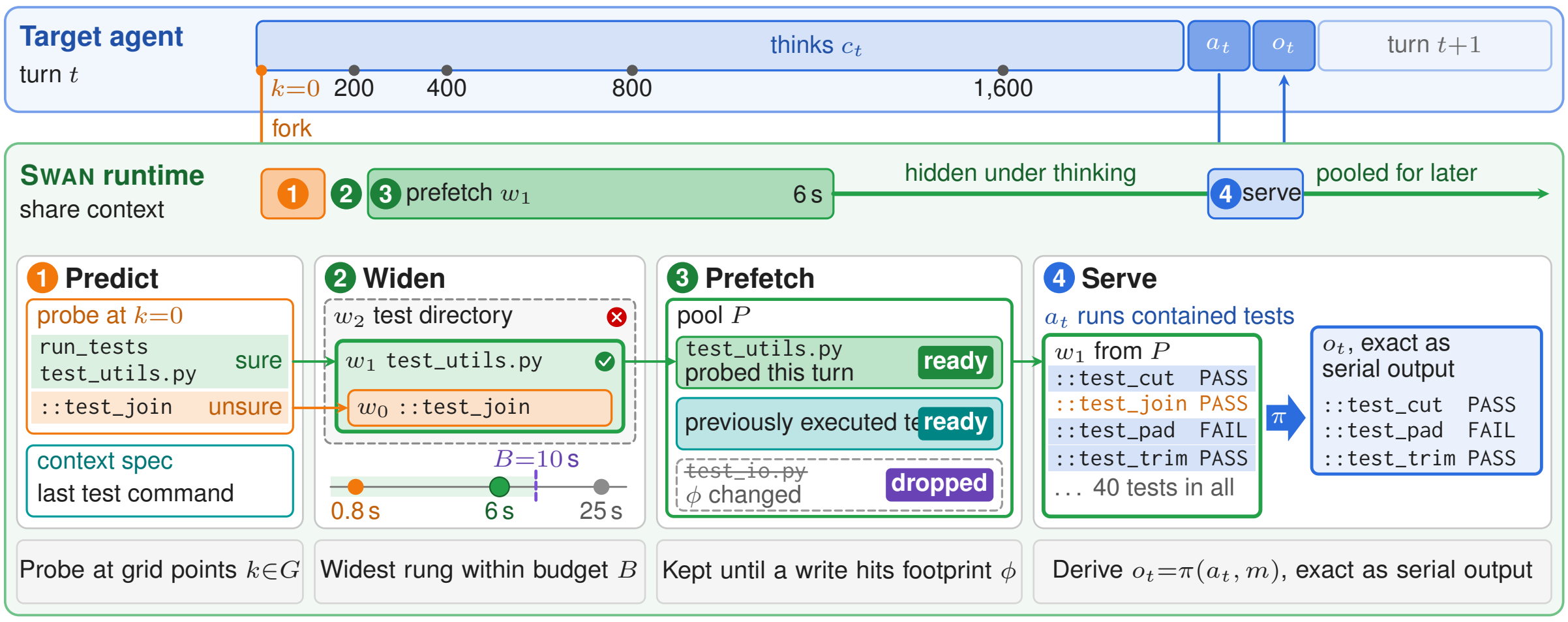

\subsection{Problem Formulation}
\label{sec:problem}

A reasoning agent operates in sequential turns, alternating between model reasoning and tool execution.
At turn $t$, the model generates a chain of thought $c_t$ and a tool call $a_t$ in time $D_t$.
The environment then executes $a_t$ on state $s_t$ and returns an observation $o_t = \obs(a_t, s_t)$ after time $T_t$.
In serial execution, the next turn begins only after the observation is available.

Speculative tool execution reduces latency by overlapping tool execution with model reasoning.
We measure its effectiveness using two complementary metrics: \emph{hit rate} and \emph{hidden share}.
Let $\mathcal{C}$ denote the set of slow-tool calls, with $T_c$ the serial latency of call $c$, $W_c$ the remaining wait time after the call is issued, and $\sigma_c=1$ if the call is served from the speculative pool, else $0$; a served call that loses a race to the real call can have $W_c>T_c$, and is counted as hiding nothing.
The \emph{hit rate} $h$ measures the fraction of calls served from speculative results:
\begin{equation}
\label{eq:hit}
h = \frac{\sum_{c\in\mathcal{C}}\sigma_c}{|\mathcal{C}|}.
\end{equation}
The \emph{hidden share} $f$ measures the fraction of serial tool latency successfully hidden:
\begin{equation}
\label{eq:hidden}
f = \frac{\sum_{c\in\mathcal{C}}\sigma_c\max(0,\,T_c-W_c)}
{\sum_{c\in\mathcal{C}}T_c}.
\end{equation}
Additional waiting caused by losing races or backend contention is accounted for in the measured end-to-end latency and reported separately in \cref{app:cost}.
Under exact-match speculation, a hit requires an identical predicted call.
\swan{} also serves calls through containment.

The end-to-end \emph{speedup} is the ratio of serial execution time to speculative execution time.
Let $s = \sum_t T_t / \sum_t(D_t+T_t)$ denote the fraction of serial execution time spent on tools.
The achievable speedup is bounded by
\begin{equation}
\label{eq:ceiling}
\mathrm{speedup} \le \frac{1}{1-fs} \le \frac{1}{1-s}.
\end{equation}
While the model, hardware, and tool backend determine the tool share $s$, speculative execution increases speedup by hiding a larger fraction $f$ of tool latency.

\subsection{Regions and Containment}
\label{sec:contract}

\swan{} replaces exact tool-call matching with region containment.
Rather than requiring a speculative call to match the agent's eventual action, a prefetched result can serve any call it provably covers.
This allows an early, imprecise prediction to remain useful even when the agent later issues a different call.

For each tool, we define a namespace of regions ordered by containment $\cover$, where $r_1 \cover r_2$ means that $r_1$ is contained in $r_2$.
The key $\kappa(a)$ identifies the region requested by a tool call $a$.
For example, a test file contains its individual tests, while a database query with fewer predicates may cover a more restrictive query.
We also define the \emph{footprint} $\phi(a)$ as the part of the environment state on which the observation of $a$ depends, such as the source tree imported by a test run.
Regions determine which prefetched results can serve a call, while footprints determine whether those results remain valid after state changes.

Given environment state $s$, $\fetch(r,s)$ materializes a region $r$ into a pool entry $m$.
A \emph{derivation} $\pi(a,m)$ recovers the exact observation of $a$ from the pooled result, or returns $\bot$ if it cannot.
We require the following properties:

\begin{definition}[Derivation]
\label{def:region}
A derivation $\pi$ is \emph{sound} if
$\pi(a,\fetch(r,s))\in\{\obs(a,s),\bot\}$,
and \emph{complete on containment} if
$\kappa(a)\cover r$ implies
$\pi(a,\fetch(r,s))=\obs(a,s)$.
\end{definition}

In practice, a derivation can filter individual tests from a file-level report or re-execute a SQL query over pooled relations, at much lower cost than the original tool execution.
Containment is certified either statically or dynamically.
A static check proves it, as with test-within-file membership or predicate subsumption for conjunctive queries \citep{chandra1977optimal,halevy2001answering}.
A dynamic check restricts re-execution to the prefetched region and rejects accesses outside it.

\subsection{Speculate Wide: Probes, Widening and Pools}
\label{sec:spec}

\paragraph{Early Speculation.}
\swan{} takes \spork{}'s probe and fires it at every point $k$ of a grid $G$ of thinking-token counts.
The first point is 0, with the prompt alone (the \emph{turn-start probe}).
The rest are 200, 400, 800 and onward, doubling up to the turn's cap.
For a thought of any length $L\ge 200$, the last probe before the call forks after more than half of it.
The thought gets at most $\log_2(L/200)+2$ probes, so the schedule needs no estimate of $L$.
Probes are never shown to the agent.
An early correct spec keeps its whole lead, because its pool entry outlives the probe.

Specs also come from the context.
Previous actions and observations can imply subsequent calls, such as rerunning previously executed tests after a code edit or visiting a page returned by a search.
Such \emph{context specs} are issued when the context changes, at a new epoch or after an observation.
They are issued before the turn's reasoning starts and cost no decoding.

\paragraph{Budget-Aware Region Widening.}
Each tool has a \emph{ladder} $w_0\cover w_1\cover\dots\cover w_J$ of successively wider regions of a spec, with $w_0=\kappa(\hat a)$ the spec itself.
Wider rungs cover more calls and cost more.
The \emph{width rule} selects the widest rung within budget $B$ using a \emph{cost gate}, $\hat c\le B$.
The cost estimate $\hat c$ is known before fetching: rows for SQL or measured seconds for tests.
The runtime fetches that rung if the probe is confident about its relation, file or URL, and otherwise fetches the spec.
Confidence is measured with \spork{}'s statistic and threshold on those tokens.
Confidence decides how wide to fetch, never whether.
A context spec's tokens come from the context.
Only its cost is checked, against an absolute cap.
If fetching a widened region can finish later or fail where fetching the spec would succeed, both are fetched.
Candidates covered by entries that will be ready in time are not fetched again.

\paragraph{Cross-Turn Result Pooling.}
Pool entries stay valid until a write meets their footprint, allowing calls to be served from results fetched in earlier turns.
This includes entries from context specs issued at the beginning of an epoch.

\subsection{Answer Narrow: Serving by Containment}
\label{sec:serve}

When the agent writes $a_t$, \swan{} looks for valid pool entries whose regions provably cover $\kappa(a_t)$.
It checks ready entries in order of arrival and serves the call using the first entry from which the observation can be successfully derived.
If covering entries are still being built, an identical one is waited on, since it is the serial call begun earlier.
Otherwise they race a serial execution of $a_t$.
With no covering entry, $a_t$ runs serially.

\paragraph{Losslessness and Dominance.}
Serving by containment provides two guarantees.

\begin{proposition}[Losslessness]
\label{prop:lossless}
Every observation \swan{} serves equals $\obs(a_t,s_t)$.\footnote{For output the call does not determine, such as a test that prints the time or SQL rows in an order the query leaves open, losslessness requires an output serial execution can return.}
\end{proposition}

\begin{proposition}[Dominance over exact match]
\label{prop:dominance}
On the same probes, \swan{} can serve from its pool every call an exact-match speculator serves.
\end{proposition}

Losslessness follows from soundness and validity, since no write after the fetch has touched $\phi(a_t)$.
Dominance holds because the spec rung $w_0(\hat a)=\kappa(\hat a)$ is always affordable, so every equality hit is a containment hit (proofs in \cref{app:method}).
Fetching the spec beside its widened region preserves its head start.
The time hidden also depends on fetch cost and contention.

\subsection{Runtime Architecture}
\label{sec:runtime}

\swan{} combines these components in a tool-agnostic runtime that probes, widens, pools and serves tool calls (\cref{fig:method}, \cref{alg:swan}).

\looseness=-1
The runtime speculates only on \emph{read-only} or \emph{sandboxable} actions.
A read-only action leaves the state unchanged.
A sandboxable action runs on a discardable copy of the state and returns the same observation, as with tests in a copy-on-write sandbox.
Other actions run serially, and state-changing ones start a new \emph{epoch}.
A canonical rendering makes observations reproducible.
It removes timings and addresses, and sorts output whose order the tool does not guarantee.

Each tool joins through a small contract.
It states which actions may be speculated, how containment is certified, how exact observations are derived and how regions widen within a cost budget.
It may also list the calls an observation implies.
\Cref{tab:instances} shows three example contracts, one per benchmark (details in \cref{app:instances}).

\begin{table}[t]
\centering\footnotesize
\setlength{\tabcolsep}{2.5pt}
\renewcommand{\arraystretch}{1.0}
\newcommand{\lspec}[1]{\textcolor{swSpec!80!black}{#1}}
\newcommand{\lwide}[1]{\textcolor{swWide!60!black}{#1}}
\newcommand{\lbase}[1]{\phantom{$\cover$}\,\lspec{#1}}
\newcommand{\lstep}[1]{$\cover$\,\lwide{#1}}
\begin{tabular}{@{}>{\raggedright\arraybackslash}p{0.8cm}>{\raggedright\arraybackslash}p{1.6cm}>{\raggedright\arraybackslash}p{3.16cm}>{\raggedright\arraybackslash}p{1.6cm}@{}}
\toprule
\textbf{Tool} & \textbf{Order} $\cover$ & \textbf{Ladder:} {\scriptsize\lspec{spec} $\cover$ \lwide{wider rungs}} & \textbf{Derive} $\pi$ \\
\midrule
\textbf{Tests} & test $\cover$ file\newline $\cover$ directory & \lbase{spec's tests} $\cover$ \lwide{files}\newline \lstep{directory} & filter the\newline per-test\newline report \\
\addlinespace[5pt]
\textbf{SQL} & predicate\newline implication;\newline column\newline inclusion & \lbase{spec query}\newline \lstep{\texttt{SELECT *}}\newline \lstep{one conjunct dropped}\newline \lstep{whole table} & re-execute\newline on pooled\newline relations \\
\addlinespace[5pt]
\textbf{Pages} & window\newline $\cover$ page & \lbase{window}\newline \lstep{whole page}\newline \lstep{last search's top pages} & cut the\newline window \\
\bottomrule
\end{tabular}
\caption{\textbf{Three example tool contracts}: tests on SWE-bench Verified, SQL on BIRD-Bigscale and pages on GAIA-Text-103.}
\label{tab:instances}
\end{table}

The contract is not limited to these tools.
File reads, \texttt{grep} and schema lookups can define containment over path prefixes and line ranges.
For tools without a useful containment relation, such as free-text search, the ladder has a single rung and \swan{} reduces to exact-match speculation.

\section{Experiments}
\label{sec:experiments}

\subsection{Setup}
\label{sec:setup}

\begin{table*}[t]
\centering\small
\setlength{\tabcolsep}{5pt}
\newcommand{\benchrow}[2]{\addlinespace[4pt]\textbf{#1} & \multicolumn{8}{c}{\footnotesize slow tool: #2} \\}
\newcommand{\serialrow}[4]{\rowcolor{black!7}Serial & \multicolumn{2}{c}{\footnotesize tool share #1} & \multicolumn{2}{c}{\footnotesize ceiling #2} & \multicolumn{2}{c}{\footnotesize tool share #3} & \multicolumn{2}{c}{\footnotesize ceiling #4} \\}
\newcommand{\ours}{\rowcolor{swWide!10}}
\newcommand{\ltz}{$<$0}
\begin{tabular}{l cccc cccc}
\toprule
& \multicolumn{4}{c}{\textbf{Qwen3-8B}} & \multicolumn{4}{c}{\textbf{Qwen3-4B}} \\
\cmidrule(lr){2-5}\cmidrule(lr){6-9}
Method & Hit & Hidden & Speedup ($\times$) & Saving (\%) & Hit & Hidden & Speedup ($\times$) & Saving (\%) \\
\midrule
\benchrow{SWE-bench Verified}{\texttt{run\_tests}}
\serialrow{3.26\%}{$1.034\times$}{1.94\%}{$1.020\times$}
\spork{} & 60.0 & 55.2 & 1.016 & 49 & 62.1 & 43.6 & 1.007 & 35 \\
Speculative Actions & 20.5 & 16.5 & 0.982 & \ltz & 14.4 & \phantom{0}7.8 & 0.974 & \ltz \\
\ours\textbf{\swan{} (ours)} & \textbf{94.9} & \textbf{85.7} & \textbf{1.023} & \textbf{70} & \textbf{90.8} & \textbf{65.6} & \textbf{1.010} & \textbf{52} \\
\benchrow{BIRD-Bigscale}{\texttt{execute\_sql}}
\serialrow{5.33\%}{$1.056\times$}{6.98\%}{$1.075\times$}
\spork{} & 20.7 & 10.8 & 1.002 & \phantom{0}5 & 18.5 & \phantom{0}7.5 & 1.007 & 10 \\
Speculative Actions & \phantom{0}3.4 & \phantom{0}0.9 & 0.950 & \ltz & \phantom{0}7.2 & \phantom{0}4.3 & 0.944 & \ltz \\
\ours\textbf{\swan{} (ours)} & \textbf{64.6} & \textbf{29.5} & \textbf{1.010} & \textbf{19} & \textbf{56.4} & \textbf{25.2} & \textbf{1.018} & \textbf{25} \\
\benchrow{GAIA-Text-103}{\texttt{visit}, \texttt{search}}
\serialrow{9.53\%}{$1.105\times$}{11.21\%}{$1.126\times$}
\spork{} & 36.2 & 37.5 & 1.010 & 10 & 28.1 & 19.5 & 1.019 & 17 \\
Speculative Actions & 10.6 & \phantom{0}9.6 & 1.006 & \phantom{0}7 & 13.5 & \phantom{0}5.4 & 1.000 & \phantom{0}0 \\
\ours\textbf{\swan{} (ours)} & \textbf{72.9} & \textbf{67.2} & \textbf{1.060} & \textbf{59} & \textbf{76.4} & \textbf{46.5} & \textbf{1.058} & \textbf{49} \\
\bottomrule
\end{tabular}
\caption{\textbf{\swan{} hides 1.5--3.4$\times$ as much tool time as \spork{} on every benchmark and model.} Every method writes the serial transcript, so all methods meet the same slow-tool calls. \emph{Hit}: calls served from the pool (\%). \emph{Hidden}: serial tool time hidden (\%). \emph{Speedup}: serial episode time over the method's. \emph{Saving}: how much of the attainable saving a method realizes. A method can at most remove all tool time, so the attainable saving is the serial tool share $s$, and Saving is $(1-1/\text{speedup})/s$. The serial row gives $s$ and the speedup ceiling $1/(1-s)$. In every block, \swan{}'s speedup is above 1, and its lead in hidden time over every baseline and in wall clock over \spork{} is above zero, all at 95\% confidence.}
\label{tab:main}
\end{table*}

\paragraph{Benchmarks.}
We evaluate three benchmarks, with one trial per instance (\cref{app:benchmarks}).
\textbf{SWE-bench Verified} \citep{jimenez2024swebench,chowdhury2024swebenchverified}, run and scored in each instance's official image.
We call BIRD's \citep{li2023bird} 240 training questions over the 13 databases whose largest table exceeds three million rows \textbf{BIRD-Bigscale}.
On the small development databases a query takes milliseconds.
\textbf{GAIA-Text-103} \citep{mialon2024gaia} consists of text-only validation questions on a \emph{frozen web}, which pins each query or URL's first response within a task.
Later requests still run at their actual latency but return the pinned content.

\paragraph{Models and Baselines.}
\looseness=-1
The main comparison uses Qwen3-8B and Qwen3-4B \citep{qwen3} with thinking enabled, sampling as the model card prescribes, served by vLLM \citep{kwon2023vllm}.
A turn may write 8{,}192 tokens, and probes decode greedily for every method.
Besides serial execution, we compare with two recent speculative tool-execution methods that are lossless, run beside the reasoning models without training, and have public code.
They represent the two ways prior work predicts a call.
\spork{} probes the agent's own reasoning, with its own probe prompt and controller.
Speculative Actions (SA) predicts from the history, with Qwen3-1.7B as the smaller model that guesses observations.
We run \spork{} without its D3, which drafts rejected probes into decoding and would speed up every method that probes alike (\cref{app:baselines}).
All three speculate on the agent's next tool call.
They differ in where their predictions come from, when they are taken and what they accept.

\paragraph{Lockstep Evaluation.}
Two sampled runs of an agent diverge within a few hundred tokens even with the same prompt and seed, because batched inference numerics depend on which requests share a batch \citep{he2025nondeterminism}.
For a call-by-call comparison, we run every method in \emph{lockstep} with the serial agent.
Batch-invariant kernels \citep{he2025nondeterminism} keep probes and pools from changing the main stream's numerics.
Each turn uses a fixed seed, and each episode starts with an empty prefix cache.
Speculative decoding is off.
Tools return the same observation for the same call on the same state, as GAIA-Text-103's frozen web does.
The main stream then depends on the transcript alone.
\Cref{prop:lossless} establishes observation-level losslessness under the tool contract; under reproducible tool observations and decoding, a method whose served observations equal serial execution thus also preserves the agent's trajectory, writing the serial transcript token for token, which we verify through token-level transcript comparisons.
All methods meet the same calls on the same state and solve the same tasks.
A wrong served observation would show up as a divergence.
Details are in \cref{app:lockstep}.

\paragraph{Metrics.}
We report the hit rate, hidden share $f$, and end-to-end speedup, as defined in \cref{sec:problem}.
Confidence intervals (95\%) come from 10{,}000 bootstrap resamples of task instances \citep{efron1994introduction}.

\subsection{Overall Performance}
\label{sec:main-results}

\Cref{tab:main} compares the methods on every benchmark and both models.
With Qwen3-8B, \swan{} hides 85.7\% of serial test time on SWE-bench Verified against 55.2\% for \spork{}, 67.2\% of GAIA-Text-103's tool time against 37.5\%, and 29.5\% of BIRD-Bigscale's query time against 10.8\%.
Every difference is significant at the 95\% level (\cref{tab:full}).
The hit rates show where the gain comes from.
\swan{} serves 94.9\% of the paired test runs and every paired \texttt{visit} on GAIA-Text-103.
It also serves 63.8\% of GAIA-Text-103's searches, which have no containment order and are served by verbatim probes.
No served observation was wrong.
Every difference from re-executing a served call is output the call does not determine: one Django test that prints the time, in every method, and SQL rows whose order or LIMIT tie the query leaves open (\cref{tab:lossless}).

\begin{figure}[t]
\centering
\begin{tikzpicture}[font=\figfont]
\begin{axis}[
  width=7.1cm, height=4.7cm,
  xmin=0, xmax=14, ymin=0.935, ymax=1.125,
  xlabel={Serial tool share $s$ (\% of the episode)}, ylabel={End-to-end speedup ($\times$)},
  xlabel style={yshift=2pt}, ylabel style={yshift=-4pt},
  ytick={0.95,1.00,1.05,1.10}, yticklabel style={/pgf/number format/.cd,fixed,precision=2,zerofill},
  tick label style={font=\figfont}, label style={font=\figfont},
  axis lines*=left, clip=false]
\addplot[name path=ceil, draw=none, domain=0:11.11, samples=50] {1/(1-x/100)};
\addplot[name path=top, draw=none, domain=0:11.11, samples=2] {1.125};
\addplot[black!4] fill between[of=ceil and top];
\addplot[black!25, line width=0.6pt, domain=0:14] {1};
\node[anchor=west, inner sep=1.5pt, text=black!70] at (axis cs:14,1) {serial};
\addplot[black!35, dashed, line width=0.5pt, domain=0:14, samples=40] {1/(1-0.25*x/100)};
\node[anchor=west, inner sep=1.5pt, text=black!70] at (axis cs:14,{1/(1-0.25*0.14)}) {25\%};
\addplot[black!35, dashed, line width=0.5pt, domain=0:14, samples=40] {1/(1-0.5*x/100)};
\node[anchor=west, inner sep=1.5pt, text=black!70] at (axis cs:14,{1/(1-0.5*0.14)}) {50\%};
\addplot[black!35, dashed, line width=0.5pt, domain=0:14, samples=40] {1/(1-0.75*x/100)};
\node[anchor=west, inner sep=1.5pt, text=black!70] at (axis cs:14,{1/(1-0.75*0.14)}) {75\%};
\addplot[black!60, line width=0.8pt, domain=0:11.11, samples=50] {1/(1-x/100)};
\node[anchor=south east, inner sep=1.5pt, text=black!80] at (axis cs:11.4,1.125) {ceiling, 100\%};
\addplot[only marks, swTool, mark=*, mark size=1.7pt] coordinates {(3.26,0.9823)};
\addplot[only marks, swTool, mark=square*, mark size=1.6pt] coordinates {(5.33,0.9498)};
\addplot[only marks, swTool, mark=triangle*, mark size=2.1pt] coordinates {(9.53,1.0065)};
\addplot[only marks, swTool, mark=o, mark size=1.7pt, thick, fill=white] coordinates {(1.94,0.9741)};
\addplot[only marks, swTool, mark=square, mark size=1.6pt, thick, fill=white] coordinates {(6.98,0.9441)};
\addplot[only marks, swTool, mark=triangle, mark size=2.1pt, thick, fill=white] coordinates {(11.21,1.0002)};
\addplot[only marks, swSpec, mark=*, mark size=1.7pt] coordinates {(3.26,1.0163)};
\addplot[only marks, swSpec, mark=square*, mark size=1.6pt] coordinates {(5.33,1.0025)};
\addplot[only marks, swSpec, mark=triangle*, mark size=2.1pt] coordinates {(9.53,1.0100)};
\addplot[only marks, swSpec, mark=o, mark size=1.7pt, thick, mark options={fill=white}] coordinates {(1.94,1.0069)};
\addplot[only marks, swSpec, mark=square, mark size=1.6pt, thick, mark options={fill=white}] coordinates {(6.98,1.0069)};
\addplot[only marks, swSpec, mark=triangle, mark size=2.1pt, thick, mark options={fill=white}] coordinates {(11.21,1.0189)};
\addplot[only marks, swWide, mark=*, mark size=1.7pt] coordinates {(3.26,1.0234)};
\addplot[only marks, swWide, mark=square*, mark size=1.6pt] coordinates {(5.33,1.0100)};
\addplot[only marks, swWide, mark=triangle*, mark size=2.1pt] coordinates {(9.53,1.0595)};
\addplot[only marks, swWide, mark=o, mark size=1.7pt, thick, mark options={fill=white}] coordinates {(1.94,1.0102)};
\addplot[only marks, swWide, mark=square, mark size=1.6pt, thick, mark options={fill=white}] coordinates {(6.98,1.0178)};
\addplot[only marks, swWide, mark=triangle, mark size=2.1pt, thick, mark options={fill=white}] coordinates {(11.21,1.0578)};
\addplot[only marks, swWide, mark=*, mark size=1.7pt] coordinates {(4.28,1.0323)};
\addplot[only marks, swWide, mark=square*, mark size=1.6pt] coordinates {(5.67,1.0106)};
\addplot[only marks, swWide, mark=triangle*, mark size=2.1pt] coordinates {(11.73,1.0746)};
\addplot[only marks, swWide!75!black, mark=o, mark size=3.1pt, line width=0.6pt] coordinates {(4.28,1.0323)};
\addplot[only marks, swWide!75!black, mark=square, mark size=3.0pt, line width=0.6pt] coordinates {(5.67,1.0106)};
\addplot[only marks, swWide!75!black, mark=triangle, mark size=3.7pt, line width=0.6pt] coordinates {(11.73,1.0746)};
\end{axis}
\node[anchor=north, font=\figsmall, align=center] at (current axis.south) [yshift=-20pt] {%
  \textcolor{swWide}{\rule{5pt}{5pt}}\,\swan{} \quad \textcolor{swSpec}{\rule{5pt}{5pt}}\,\spork{} \quad \textcolor{swTool}{\rule{5pt}{5pt}}\,SA \qquad filled: Qwen3-8B, open: Qwen3-4B\\[1pt]
  $\bullet$ SWE-bench Verified \enspace $\blacksquare$ BIRD-Bigscale \enspace $\blacktriangle$ GAIA-Text-103\\[1pt]
  \tikz[baseline=-0.6ex]{\fill[swWide] (0,0) circle (1.4pt); \draw[swWide!75!black, line width=0.5pt] (0,0) circle (2.7pt);}\,with n-gram spec.\ decoding};
\end{tikzpicture}
\caption{\textbf{The gain is the hidden time applied to the tool share.} Main lockstep runs against serial tool share $s$. Curves hide the labelled share of the tool time, and no method can pass the ceiling into the shaded region. On SWE-bench Verified and GAIA-Text-103 \swan{} turns 49--70\% of the attainable saving into wall-clock time with both models. Ringed markers show projections from the recorded lockstep runs using measured n-gram decoding speedups (\cref{app:deploy}).}
\label{fig:ceiling}
\end{figure}
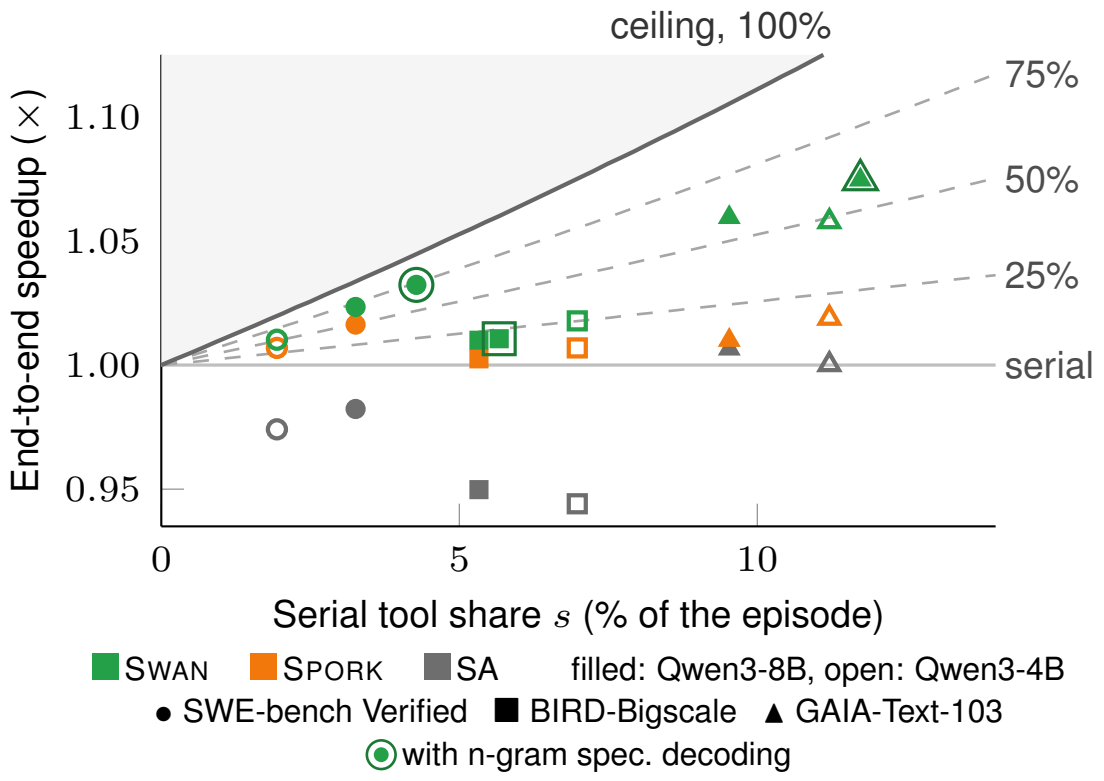

\paragraph{End-to-End Speedup.}
With Qwen3-8B, \swan{} is $1.023\times$ faster than serial on SWE-bench Verified (\cref{fig:ceiling}), where tests take 3.26\% of the wall clock (ceiling $1.034\times$).
It is $1.060\times$ faster on GAIA-Text-103 ($1.105\times$) and $1.010\times$ on BIRD-Bigscale ($1.056\times$).
\spork{} reaches $1.016\times$, $1.010\times$ and $1.002\times$.
Lockstep runs every method on identical work, so even a small lead is resolved.
With Qwen3-8B, \spork{} takes 0.71\% (95\% CI 0.52--0.89), 0.74\% (0.35--1.18) and 4.90\% (1.26--11.48) longer than \swan{} on SWE-bench Verified, BIRD-Bigscale and GAIA-Text-103.
With Qwen3-4B it takes 0.33\% (0.20--0.47), 1.07\% (0.48--1.81) and 3.82\% (2.40--5.62) longer.
Of the attainable saving $s$, \swan{} realizes 19 to 70\% with both models, against 5 to 49\% for \spork{}.
SA is slower than serial on SWE-bench Verified and BIRD-Bigscale, because the agent decodes its candidates beside the next turn.

\paragraph{Cost of Speculation.}
\swan{}'s pools cost 4.4 to 9.2 times the serial tool time
in work. This work runs on CPU cores beside the agent,
off its critical path.
On the GPU, self-speculation shares the agent's model
weights and prefix KV cache, avoiding a separate
drafter and redundant context prefill.
Probes run in the agent's serving batch and fork from
its partial reasoning.
The agent's own token probabilities give their confidence.
Unlike smaller-model speculation, this requires no
additional model memory, training or alignment.
Despite the extra probe decoding, \swan{}'s GPU time
per episode is no higher than serial's (\cref{tab:cost}).
\swan{} achieves greater speedups under moderate concurrency and remains beneficial through 32 concurrent agents sharing a single inference engine on both BIRD-Bigscale and GAIA-Text-103 (\cref{app:concurrent}).

\paragraph{Performance Across Model Sizes.}
Qwen3-4B produces shorter reasoning traces than Qwen3-8B before slow calls on SWE-bench Verified (median 686 vs.\ 968 tokens) and GAIA-Text-103 (835 vs.\ 1{,}201), leaving less lead time for prefetching.
Nevertheless, \swan{} hides 1.5--3.4 times as much tool time as \spork{} across both model sizes and all three benchmarks.
With Qwen3-32B on GAIA-Text-103, \swan{} hides 88.9\% of tool time against 65.4\% for \spork{}, achieving a $1.011\times$ end-to-end speedup (\cref{app:gaia-32b}).

\section{Analysis}
\label{sec:analysis}

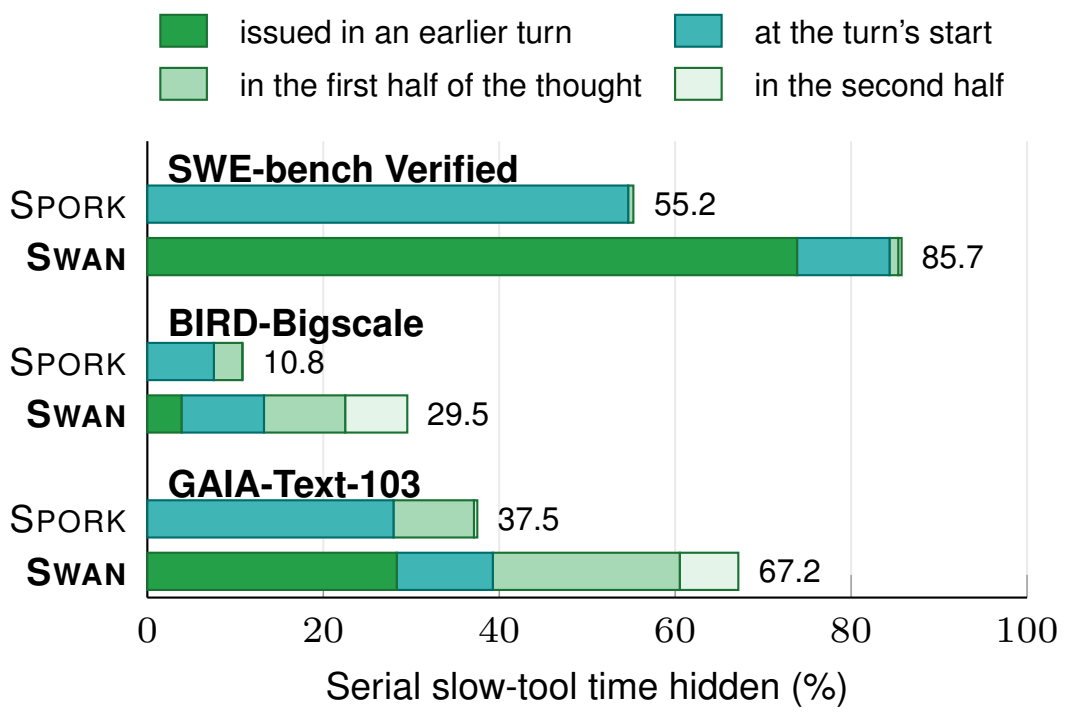
\begin{figure}[t]
\centering
\begin{tikzpicture}[font=\figfont]
\begin{axis}[
  width=7.4cm, height=4.6cm, xbar stacked, bar width=7pt,
  xmin=0, xmax=100, ymin=0.3, ymax=9.0,
  ytick={0.8,1.8,3.8,4.8,6.8,7.8}, yticklabels={\textbf{\swan{}},\spork{},\textbf{\swan{}},\spork{},\textbf{\swan{}},\spork{}},
  xlabel={Serial slow-tool time hidden (\%)}, xlabel style={yshift=2pt},
  tick label style={font=\figfont}, label style={font=\figfont},
  axis lines*=left, xmajorgrids, grid style={black!8}, clip=false,
  legend style={font=\figsmall, draw=none, fill=none, at={(0.5,1.03)}, anchor=south, legend columns=2, column sep=4pt},
  legend cell align=left, reverse legend=false]
\addplot[fill=swWide, draw=swWide!70!black] coordinates {(28.35,0.8) (0,1.8) (3.88,3.8) (0,4.8) (73.86,6.8) (0,7.8)};
\addlegendentry{issued in an earlier turn}
\addplot[fill=swZero!75, draw=swZero!70!black] coordinates {(10.92,0.8) (27.98,1.8) (9.38,3.8) (7.56,4.8) (10.51,6.8) (54.66,7.8)};
\addlegendentry{at the turn's start}
\addplot[fill=swWide!40, draw=swWide!70!black] coordinates {(21.25,0.8) (9.15,1.8) (9.23,3.8) (3.22,4.8) (0.99,6.8) (0.59,7.8)};
\addlegendentry{in the first half of the thought}
\addplot[fill=swWide!12, draw=swWide!70!black] coordinates {(6.66,0.8) (0.38,1.8) (7.06,3.8) (0.03,4.8) (0.38,6.8) (0.00,7.8)};
\addlegendentry{in the second half}
\node[anchor=west, font=\figsmall] at (axis cs:85.7,6.8) {85.7};
\node[anchor=west, font=\figsmall] at (axis cs:55.3,7.8) {55.2};
\node[anchor=west, font=\figsmall] at (axis cs:29.5,3.8) {29.5};
\node[anchor=west, font=\figsmall] at (axis cs:10.8,4.8) {10.8};
\node[anchor=west, font=\figsmall] at (axis cs:67.2,0.8) {67.2};
\node[anchor=west, font=\figsmall] at (axis cs:37.5,1.8) {37.5};
\node[anchor=west, font=\figfont\bfseries] at (axis cs:0,8.47) {SWE-bench Verified};
\node[anchor=west, font=\figfont\bfseries] at (axis cs:0,5.47) {BIRD-Bigscale};
\node[anchor=west, font=\figfont\bfseries] at (axis cs:0,2.47) {GAIA-Text-103};
\end{axis}
\end{tikzpicture}
\caption{\textbf{\swan{} issues its prefetches earlier.} Hidden slow-tool time with Qwen3-8B, split by when the fetch for each serving entry was issued: in an earlier turn, at the turn's start, or in the first or second half of the thought.}
\label{fig:issue}
\end{figure}

\paragraph{\swan{} Prefetches Earlier.}
\looseness=-1
In \cref{fig:issue}, most of \spork{}'s hidden time comes from its probe at the start of the turn.
\swan{}'s comes from earlier and from more points of the thought.
On SWE-bench Verified, entries fetched in an earlier turn hide 74 of its 86 points.
The agent's last test command is prefetched at the beginning of a new epoch, anticipating subsequent test runs during iterative debugging.
On GAIA-Text-103 the grid hides 28 points during the thought, against 10 for \spork{}.
Entries from earlier turns, such as the pages of the last search, hide 28 more.
On BIRD-Bigscale the grid hides 16 points during the thought, against 3 for \spork{}.

\begin{table}[t]
\centering\footnotesize
\setlength{\tabcolsep}{2.4pt}
\begin{tabular}{>{\raggedright\arraybackslash}p{3.2cm}ccc}
\toprule
Hidden (\%) & \shortstack{SWE-bench\\Verified} & \shortstack{BIRD-\\Bigscale} & \shortstack{GAIA-\\Text-103} \\
\midrule
\rowcolor{swWide!10}\textbf{\swan{}} & \textbf{85.7} & \textbf{29.5} & \textbf{64.3} \\
\hangindent=1em\quad $-$ context specs and wider rungs & 77.0 & 29.3 & 63.8 \\
\quad $-$ cross-turn pools & 72.5 & 29.9 & 60.9 \\
\quad $-$ cost gate & 86.8 & 10.5 & 64.3 \\
\addlinespace
\rowcolor{swSpec!9}\spork{} & 55.2 & 10.8 & 37.5 \\
\bottomrule
\end{tabular}
\caption{\looseness=-1\textbf{What each part of \swan{} adds} (Qwen3-8B). Each row removes one design choice; without context specs and wider rungs, \swan{} keeps its grid, containment and pool lifetime but fetches only the probes' verbatim specs. On GAIA-Text-103, \swan{} and its variants run as one batch of their own. The cross-turn row is a later live run whose hidden share of each call is applied to that call's latency in the \swan{} run. Without the cost gate, SWE-bench Verified keeps its hidden share at 3.7 times \swan{}'s pool work; GAIA-Text-103's budget is a width cap, so there the gate never narrows.}
\label{tab:ablation}
\end{table}

\paragraph{Cost-Aware Widening Improves Prefetch Effectiveness and Efficiency.}
\looseness=-1
Wider regions cover more potential calls, but their
prefetches must finish in time to hide tool latency.
\swan{} balances coverage and execution cost by
selecting the widest region within a per-tool budget.
On BIRD-Bigscale, cost gating increases hidden tool
time from 10.5\% to 29.5\% (\cref{tab:ablation}).
On SWE-bench Verified, it reduces pool work by
3.7$\times$ while still hiding 85.7\% of tool time.

\paragraph{Containment Also Lifts Another Method's Predictions.}
SA\,+\,\swan{} passes SA's candidates, which come from the history rather than the reasoning, through \swan{}'s width rule and serves them by containment.
It serves 59.3\% of SWE-bench Verified's paired test runs against SA's 20.5\%, 14.7\% of BIRD-Bigscale's queries against 3.4\% and 21.6\% of GAIA-Text-103's calls against 10.6\%.
It also hides more tool time than SA on every benchmark, each difference significant at the 95\% level (\cref{tab:stack}).
Candidates that name the right test file, table or page but not the exact call become hits.

\paragraph{Independent Contribution of Containment.}
To isolate the contribution of containment-based serving, we compare it with exact-match-only serving under the same candidate stream, probe schedule, and pooling policy.
On SWE-bench Verified, containment increases the hit rate from 73.4\% to 87.4\% and hidden tool time from 64.6\% to 77.0\% (\cref{app:ablation}).
These results demonstrate the independent benefit of containment beyond multi-point probing and cross-turn pooling.
\looseness=-1

\looseness=-1
The ablations in \cref{tab:ablation} (with confidence intervals in \cref{tab:ablation-full}) support \swan{}'s design choices: context specs and widening, cross-turn pools and the cost gate.

\section{Related Work}
\label{sec:related}

\paragraph{Speculative Tool Execution.}
Besides \spork{} \citep{bai2026spork} and Speculative Actions \citep{specactions2025}, an agent can be trained to predict its own next call \citep{ji2026speculate}.
PASTE \citep{paste2026} predicts calls from recurring agent patterns.
AOSpec \citep{chen2026aospec} speculates actions and observations together, and SpecHop \citep{saberi2026spechop} speculates observations with faster but less reliable tools.
All of these accept a speculation only if the predicted call or observation equals the real one.
\swan{} keeps the fork and replaces equality with provable containment, which also lets it widen calls that the task or the last observation implies.
Speculative planning \citep{hua2024interactive,idlespec2026} speculates whole plans, and ToolSpec \citep{toolspec2026} accelerates the decoding of tool-call tokens.

\paragraph{Parallel and Asynchronous Tool Calling.}
\looseness=-1
LLMCompiler \citep{kim2024llmcompiler} runs independent calls in parallel once they are known.
Asynchronous function calling \citep{gim2024asynclm,feng2026asyncfc} lets the model keep decoding while calls run, and Conveyor \citep{xu2024conveyor} starts a tool on the part of a call already decoded.
\swan{} starts tools while reasoning about their calls.

\paragraph{Speculative Decoding.}
Draft-and-verify decoding \citep{leviathan2023fast,chen2023accelerating} speeds token generation losslessly, with drafts from a smaller model, extra decoding heads \citep{cai2024medusa,li2024eagle}, the model itself \citep{zhang2024draft} or n-grams \citep{fu2024lookahead,yang2023inference}.
It shortens $D_t$ and composes with \swan{} (\cref{app:sd}).

\paragraph{Speculation, Prefetching and Containment in Systems.}
\swan{} builds on speculative execution \citep{smith1981study,nightingale2005speculator}, prefetching \citep{patterson1995informed} and semantic caching with query containment \citep{dar1996semantic,chandra1977optimal,halevy2001answering}.
It never rolls back, since it prefetches only read-only and sandboxable actions.
It extends containment from queries to test runs and web pages.
\swan{} differs from SpeQL \citep{li2025speql}, which explores speculative query planning and the materialization of intermediate tables for interactive SQL querying, anticipating queries while users are still typing: \swan{} performs speculative tool execution during LLM agent reasoning, where tool calls are dynamically determined across multiple reasoning and execution turns.

\section{Conclusion}
Speculating on a call string asks a reasoning agent to know its next action before it has reasoned about it.
Speculating on a region asks only that the action fall inside something the reasoning, the task or the last observation already points to.
\swan{} turns that weaker requirement into prefetches that start early, cover near misses and outlive the turn.
It serves only observations that provably equal serial execution, and a tool joins through one contract that serves every task.
In the main lockstep comparison, \swan{} hides 1.5 to 3.4 times as much tool time as exact-match speculation on every benchmark and model.
It hides 85.7\% of serial test time on SWE-bench Verified with Qwen3-8B and realizes up to 70\% of the attainable end-to-end saving.
As token decoding continues to accelerate, tool execution will account for a growing share of agent latency, creating greater opportunities for SWAN to hide tool time and deliver increasingly substantial end-to-end speedups.

\section*{Limitations}
\swan{} hides the time an agent waits for its tools, so its end-to-end gain is bounded by the share of the episode spent in slow tools.
For today's reasoning agents on our benchmarks this share is a few percent, because thinking takes most of each episode.
\swan{}'s gain grows with it as decoding gets faster or tools get slower.
\swan{} widens only calls to tools whose arguments are ordered by containment and whose observations are reproducible, so that the observation of a narrower call can be derived from that of a wider one.
It prefetches only actions that leave the agent's state unchanged, and every action that writes to that state runs when the agent calls it.

\section*{Ethical Considerations}
\looseness=-1
\swan{} serves only observations equal to serial execution and prefetches only actions that leave the agent's state unchanged.
Under the tool contract and reproducible execution, the agent therefore takes the same actions and gives the same answers.
Its prefetches add requests to tool backends, including web services when the agent browses.
The cost budget bounds them per dispatch, and a deployment should keep them within each service's terms of use.
We use public benchmarks only for evaluation, as their creators intend, and collect no data from people.

\begingroup
\let\swOriginalBibitem\bibitem
\renewcommand{\bibitem}[2][]{%
  \swOriginalBibitem[#1]{#2}%
  \def\swBibKey{#2}%
  \def\swTightKey{mialon2024gaia}%
  \ifx\swBibKey\swTightKey\looseness=-1\relax\fi
  \def\swTightKey{patterson1995informed}%
  \ifx\swBibKey\swTightKey\looseness=-1\relax\fi
}
\bibliography{swan}
\endgroup

\appendix
\setcounter{dbltopnumber}{3}\renewcommand{\dbltopfraction}{0.95}\renewcommand{\dblfloatpagefraction}{0.7}
\setcounter{topnumber}{3}\renewcommand{\topfraction}{0.95}\renewcommand{\floatpagefraction}{0.7}
\setcounter{totalnumber}{5}\renewcommand{\textfraction}{0.05}
\makeatletter\setlength{\@fptop}{0pt}\setlength{\@fpbot}{0pt plus 1fil}\setlength{\@dblfptop}{0pt}\setlength{\@dblfpbot}{0pt plus 1fil}\setlength{\@fpsep}{14pt plus 4pt}\setlength{\@dblfpsep}{14pt plus 4pt}\makeatother

\section{Method Details}
\label{app:method}

\paragraph{Region Systems.}
Formally, a tool environment is $E=(S,A,O,\mathrm{exec})$ with $\mathrm{exec}: A\times S\to O\times S$; we write $\obs(a,s)$ and $\mathrm{next}(a,s)$ for its two components, and an action is \emph{read-only} if $\mathrm{next}(a,s)=s$ for all $s$.
A region system for a tool is a tuple $(R,\cover,\kappa,\phi,\fetch,\pi)$.
$(R,\cover)$ is a partial order, the tool's namespace at every granularity.
The key $\kappa:A\to R$ maps an action to the region its result is selected from, the footprint $\phi:A\to 2^S$ is the part of the state the observation may depend on, $\fetch(r,s)$ materializes region $r$ at state $s$ into a pool entry $m$, and the derivation $\pi:A\times M\to O\cup\{\bot\}$ is sound and complete on containment (\cref{def:region}).
The key and the footprint differ in general: a test run's key is its node set, but its observation depends on the whole source tree, since the tests import it.
\swan{} looks up pool entries by key and invalidates them by footprint.
A static certificate also covers file reads by a path-prefix check.
A derivation can also \emph{fold} finer partial results into an action's grain, for decomposable aggregates; in every case $\mathrm{cost}(\pi)\ll\mathrm{cost}(\mathrm{exec}(a))$.
A tool contract is a region system together with a ladder and a cost estimate, a safety class and, optionally, the calls an observation of the tool implies; nothing in a contract refers to a task, so one contract serves every task that uses the tool.

\paragraph{Proofs.}
\emph{\Cref{prop:lossless}.} A served value is $\pi(a_t,m)$ with $m=\fetch(r,s_0)$ valid for $a_t$ and $\kappa(a_t)\cover r$ certified.
Soundness gives $\pi(a_t,m)\in\{\obs(a_t,s_0),\bot\}$, and a served value is not $\bot$.
Validity means that no write since $s_0$ touched $\phi(a_t)$, so $\obs(a_t,s_0)=\obs(a_t,s_t)$.
\emph{\Cref{prop:dominance}.} The spec rung is $w_0(\hat a)=\kappa(\hat a)$, and it is always affordable.
If $\hat a=a_t$, then $\kappa(a_t)\cover w_0(\hat a)$ holds trivially, so every exact-match hit is also a containment hit; wider rungs can only add hits.

\begin{algorithm}[t]
\caption{\swan{} on one turn. The contract gives $\kappa$, $\cover$, the ladder $w_0{=}\kappa\cover\dots\cover w_J$, the cost estimate $\hat c$, the derivation $\pi$ and the footprint $\phi$; $P$ and the epoch persist across turns. A probe decodes a call greedily from the thought cut at $k$; a context spec counts as sure, with an absolute budget $B$; $\mathit{sib}$ marks tools for which fetching a widened region can lose to fetching the spec.}
\label{alg:swan}
\footnotesize
\begin{algorithmic}[1]
\Procedure{Turn}{$h_t$}
  \State \Call{Widen}{$\hat s$} for each context spec $\hat s$
  \State at each $k\in G$ of $c_t$: \Call{Widen}{$\textsc{probe}(h_t,c_t[{:}k])$}
  \If{$a_t$ writes}
    \State $o_t\gets\mathrm{exec}(a_t)$; invalidate $\phi(a_t)$; new epoch
  \Else\ $o_t\gets$ \Call{Serve}{$a_t$}
  \EndIf
\EndProcedure
\Procedure{Widen}{$\hat a$}
  \State $j\gets\max\{i:\hat c(w_i(\hat a))\le B(\hat a)\}$
  \State $\mathit{sure}\gets j>0\wedge$ confident on the tokens $w_j$ reads
  \IfThen{$\mathit{sure}$}{\Call{Dispatch}{$w_j(\hat a)$}}
  \IfThen{$\neg\mathit{sure}\vee\mathit{sib}$}{\Call{Dispatch}{$w_0(\hat a)$}}
\EndProcedure
\Procedure{Dispatch}{$r$}
  \State unless $r$ is covered in time, build $\fetch(r)$ into $P$
\EndProcedure
\Procedure{Serve}{$a$}
  \For{ready valid $e\in P$ with $\kappa(a)\cover r_e$, oldest first}
    \IfThen{$\pi(a,m_e)\neq\bot$}{\Return $\pi(a,m_e)$}
  \EndFor
  \State \Return an identical building entry, else race covering ones with $\mathrm{exec}(a)$
\EndProcedure
\end{algorithmic}
\end{algorithm}

\paragraph{The Grid.}
The offset of 200 tokens is the median thinking length on BIRD-Bigscale's training questions.
On every benchmark \swan{} hides more tool time with its full grid than with the turn-start probe alone or with the grid without it (\cref{tab:grid}).
For $L\ge 400$ the probe before the last was forked after more than a quarter of the thought, and the later specs an early correct spec covers are not fetched again.
\looseness=-1

\paragraph{The Width Rule in Detail.}
Both the probability that a rung covers the real call and the rung's fetch cost are non-decreasing in the rung index.
A rung is affordable when $\hat c(w_i(\hat a))\le B(\hat a)$ for a budget stated relative to the spec, and the spec $w_0$ is always affordable; a context spec has no deadline, so its budget is an absolute cap rather than a multiple of the spec's cost.
Containment in space is not enough; a covering entry must also be ready in time, and its fetch must succeed.
A whole test file can take ten times as long as the one test the agent asks for, and an edit that breaks an import turns a module-wide test run into a collection error, from which only the identical call can be served.
If fetching a widened region can lose a call in either way, \swan{} also fetches the spec for each complete prediction on separate workers, so it never queues behind the widened region; on the same probe \swan{}'s dispatches are then a superset of \spork{}'s.
When both fetches cost the same, as when a scan's superset is another scan, the sibling would only compete for the backend, and \swan{} does not fetch it.
A still-building entry counts as covering a prediction only if it will be ready no later than a fresh fetch of that prediction.
An entry that ended in an error serves only the identical call and hands any other call to the next entry.
The budget bounds \emph{contention}, a speculative fetch delaying the real call on a shared backend, and \cref{tab:cost} counts every such event.

\paragraph{The Baselines in the Same Terms.}
Every method runs the loop of \cref{alg:swan} and differs in where its specs come from, how wide it fetches and what it accepts.
\spork{} probes on its own schedule, has a one-rung ladder, dispatches the first spec whose D2 statistic passes $\theta$ and then stops probing, and serves only the identical call of the same turn.
Speculative Actions takes its specs from the agent's three candidates, proposed once per turn from a smaller model's guess of the last observation, and also serves only the identical call of that turn; SA\,+\,\swan{} passes the same specs through the width rule and serves by containment.
The epochs are shared, while the pool that outlives a turn and the dedupe by containment are \swan{}'s.

\subsection{The Three Contracts}
\label{app:instances}

\paragraph{Sandboxed Test Runs.}
A pool entry holds the report from a test-runner process executed on a copy-on-write snapshot of the repository inside the instance's image, so a prefetch never changes the tree the agent sees.
The report contains canonicalized per-test outcomes sorted by test id.
For a contained test call, the requested outcomes are extracted from the pooled report.
Any edit invalidates every test entry, since tests may depend on the entire source tree.
A rung is affordable if its measured cost is at most $\max(10\,\text{s}, 4\times)$ the spec's own run and at most 300\,s; a rung with an unmeasured file is unaffordable.
On SWE-bench Verified, the agent identifies relevant tests or writes its own tests and decides when to execute them. After a code edit, the last test command is used as a context spec.

\paragraph{Trapped Re-Execution for SQL.}
Each pool entry holds relations inside an in-memory engine that attaches only those tables, the real query is rewritten onto them, and any reference to an unpooled table fails loudly.
Costs are estimated row counts, entries are capped at $2\times10^5$ rows, and the cap is the budget; the context spec is the schema of the question's database.
Results are compared as multisets unless the query fixes an order.

\paragraph{Pages.}
A page entry holds the whole rendered page, so it covers every window of its URL.
A width cap of five pages beside the spec replaces the cost estimate, and the context specs are the pages a search lists and the URLs in the task.

\section{Experimental Details}
\label{app:details}

\subsection{Benchmarks}
\label{app:benchmarks}
\textbf{SWE-bench Verified} contains 500 instances that human annotators verified as well specified; instances run, and are scored, in their official images.
\textbf{BIRD-Bigscale}: our subset of 240 training questions over the 13 databases whose largest table exceeds three million rows; on the source benchmark's small development databases a query takes milliseconds and there is nothing to hide.
\textbf{GAIA-Text-103}: the 103 text-only validation questions that deep-research agents commonly report, since the remaining questions require file or vision tools.
Search results and rendered pages drift between repeated requests, which would break both losslessness and lockstep, so we run a frozen web: within a task the first real execution of a query or URL is pinned, and every later execution of it is still made, so its latency is real, but returns the pinned content.
All methods within a run observe the same web.
The frozen web fixes what a page or a search returns but not how long it takes, so all methods run a GAIA-Text-103 task on one worker within one time window.
\paragraph{Agent Harnesses.}
We use ReAct-style agent harnesses \citep{yao2023react}.
The agent alternates between reasoning, tool calling,
and observing tool results, with benchmark-specific tools.
All methods share the same harness within each benchmark.

\paragraph{Licenses and Intended Use.}
The harness for SWE-bench Verified is released under the MIT license; its dataset card states no license of its own, and the repositories its tasks come from carry licenses that permit this use \citep{jimenez2024swebench}.
BIRD-Bigscale's source dataset is released under CC BY-SA 4.0; GAIA-Text-103's source dataset card states no license and asks that its validation and test sets not be reshared in a crawlable form, and we do not reshare them.
The Qwen3 models, vLLM, Playwright and the code of Speculative Actions are released under Apache 2.0, the code of \spork{} under the MIT license, and SQLite is in the public domain; search results come from the Serper API under its terms of service.
We use the benchmarks only to evaluate agents, and the models and code only for research, as their creators intend.
All three benchmarks are in English, we collect no data from people, and the frozen web keeps the pages and search results retrieved during a task only to replay them within that task.

\subsection{Lockstep}
\label{app:lockstep}
Lockstep makes the agent's main decoding stream a function of its transcript alone, so that every method whose served observations equal serial execution writes the serial transcript.
It has five components and one check.
\begin{enumerate}\setlength\itemsep{0pt}
\item \emph{Batch-invariant kernels.} The agent's engine, and SA's speculator engine beside it, run vLLM's batch-invariant mode \citep{he2025nondeterminism}, in which matrix multiplications, attention and normalizations reduce in an order that does not depend on the batch. Probes and pool requests share the engine with the main stream, and without this mode a request in flight beside it changes the main stream's logits in their last bits and, a few hundred tokens later, its tokens.
\item \emph{A seed per turn.} Both agents sample at temperature 0.6, top-$p$ 0.95 and top-$k$ 20 with seed 1234 plus the turn index for every method, so the sampler draws the same numbers from the same logits; probes decode greedily and draw none.
\item \emph{An empty prefix cache.} The engine's prefix cache, which reuses the key-value cache of shared prompt prefixes \citep{zheng2024sglang}, is emptied before every episode, so the prefixes it serves from cache and the ones it recomputes, which take different kernel paths, line up across methods.
\item \emph{No speculative decoding.} With probes in flight, speculative decoding does not keep the main stream identical to serial (\cref{app:sd}).
\item \emph{Reproducible tools.} A call on the same state returns the same observation: GAIA-Text-103 runs on the frozen web, SWE-bench Verified tests run in the instance's official image with outcomes reported sorted by test id, and BIRD-Bigscale's queries are read-only.
\end{enumerate}
We validate lockstep execution by comparing each
speculative episode's transcript with its serial
counterpart byte for byte.
All methods therefore produce identical reasoning,
tool calls, observations, and task outcomes,
enabling fair call-by-call comparisons on the same
actions and environment states.
Task performance is identical across methods
and reported once per block in \cref{tab:full}.

\subsection{Hardware}
\label{app:hardware}
Unless otherwise stated, results are reported on an H200 GPU.
The exceptions are:
\begin{itemize}\setlength\itemsep{0pt}
\item \textbf{A100:} the probe trajectories in \cref{fig:tradeoff}; the cost and liveness measurements in \cref{tab:cost}; and the additional GAIA-Text-103 n-gram speculative-decoding comparison in \cref{app:sd}.
\item \textbf{A40:} the BIRD-Bigscale reasoning-budget experiment in \cref{sec:analysis}.
\end{itemize}
Databases and test trees are staged on node-local storage; \cref{app:compute} lists compute resources.

\subsection{Compute and Software}
\label{app:compute}
The project used approximately 3{,}100 GPU-hours, including preliminary experiments and development, on NVIDIA H200 (141\,GB), A100 (40\,GB) and A40 (48\,GB) GPUs.
The evaluations use one GPU per worker, with independent workers running in parallel, AMD EPYC or Intel Xeon CPUs, and 24--96\,GB of host memory per worker.
Prefetches run on CPU cores beside the agent; each worker runs six probe threads and three pool-building threads.
All runs use Python 3.12, vLLM 0.28.0, PyTorch 2.13.0 with CUDA 13.0 and Transformers 5.17.0; the tools use SQLite 3.49.1 and Playwright 1.63 with Chromium.
The main comparison uses Qwen3-8B with 8.2B parameters, Qwen3-4B with 4.0B, and SA's speculator Qwen3-1.7B with 2.0B, all in bfloat16.
We also evaluate Qwen3-32B on GAIA-Text-103 (\cref{app:gaia-32b}).
\looseness=-1

\section{Baselines in Our Setting}
\label{app:baselines}
We run \spork{} and SA from their authors' released code, in the same agent, engine, tools and lockstep as \swan{}.
Each keeps its own prompts and acceptance rule, \spork{} its probe schedule and D2 gate ($\theta=0.90$) and SA its Qwen3-1.7B speculator and three candidates per call, and neither receives any part of \swan{}.
We change only what our setting forces:
\begin{enumerate}\setlength\itemsep{0pt}
\item \spork{}'s probe may write 512 tokens instead of 160, since 37\% of the probes that predict a SWE-bench Verified test run are longer; D2 still scores the same first fifteen tokens.
\item All methods accepting by equality treat calls differing only in whitespace, default arguments or test-selection order as equal, extending \spork{}'s sorting of argument keys.
\item SA dispatches a candidate proposed during a write once the write has landed; its own benchmarks have no writes.
\item \spork{} runs without D3, which reuses probe tokens
for speculative decoding. Our lockstep protocol disables
speculative decoding for all methods to preserve identical
serial transcripts. This is a shared evaluation constraint. Enabling speculative decoding can benefit both \spork{} and \swan{}.\end{enumerate}

SA is slower than serial on SWE-bench Verified
and BIRD-Bigscale, as its separate small-model speculator
and agent-decoded candidates introduce overhead that outweighs
the tool latency saved (\cref{tab:full,tab:cost}).

\section{Full Results}
\label{app:full}
\begin{table*}[t]
\centering\footnotesize
\setlength{\tabcolsep}{10pt}
\newcommand{\benchhead}[1]{\addlinespace[4pt]\multicolumn{5}{l}{\textbf{#1}} \\}
\newcommand{\blockhead}[2]{\addlinespace[0.5pt]\multicolumn{5}{l}{\textit{#1}: #2} \\}
\begin{tabular}{lcccc}
\toprule
Method & Hit (\%) & $f$ (\%) & \swan{} gain (pp) [95\% CI] & Speedup vs.\ serial [95\% CI] \\
\midrule
\benchhead{SWE-bench Verified}
\blockhead{Qwen3-8B}{643 paired \texttt{run\_tests} calls; $s={}$3.26\%, ceiling $1.034\times$; resolved 12.2\%}
\spork{} & 60.0 & 55.2 & 1.17 [0.98, 1.36] & 1.0163 [1.0140, 1.0187] \\
SA & 20.5 & 16.5 & 2.65 [2.40, 2.92] & 0.9823 [0.9789, 0.9854] \\
\addlinespace[2pt]
\rowcolor{swWide!10}\textbf{\swan{}} & 94.9 & 85.7 & -- & 1.0234 [1.0208, 1.0261] \\
\blockhead{Qwen3-4B}{306 paired \texttt{run\_tests} calls; $s={}$1.94\%, ceiling $1.020\times$; resolved 11.8\%}
\spork{} & 62.1 & 43.6 & 0.79 [0.62, 0.99] & 1.0069 [1.0051, 1.0088] \\
SA & 14.4 & 7.8 & 2.08 [1.84, 2.36] & 0.9741 [0.9703, 0.9770] \\
\addlinespace[2pt]
\rowcolor{swWide!10}\textbf{\swan{}} & 90.8 & 65.6 & -- & 1.0102 [1.0083, 1.0122] \\
\benchhead{BIRD-Bigscale}
\blockhead{Qwen3-8B}{294 paired \texttt{execute\_sql} calls; $s={}$5.33\%, ceiling $1.056\times$; accuracy 51.7\%}
\spork{} & 20.7 & 10.8 & 0.91 [0.55, 1.30] & 1.0025 [0.9999, 1.0054] \\
SA & 3.4 & 0.9 & 1.39 [1.05, 1.76] & 0.9498 [0.9461, 0.9534] \\
\addlinespace[2pt]
\rowcolor{swWide!10}\textbf{\swan{}} & 64.6 & 29.5 & -- & 1.0100 [1.0058, 1.0146] \\
\blockhead{Qwen3-4B}{195 paired \texttt{execute\_sql} calls; $s={}$6.98\%, ceiling $1.075\times$; accuracy 49.6\%}
\spork{} & 18.5 & 7.5 & 1.11 [0.58, 1.78] & 1.0069 [1.0034, 1.0114] \\
SA & 7.2 & 4.3 & 1.31 [0.77, 1.98] & 0.9441 [0.9363, 0.9518] \\
\addlinespace[2pt]
\rowcolor{swWide!10}\textbf{\swan{}} & 56.4 & 25.2 & -- & 1.0178 [1.0099, 1.0276] \\
\benchhead{GAIA-Text-103}
\blockhead{Qwen3-8B}{50 paired \texttt{visit} and 149 \texttt{search} calls; $s={}$9.53\%, ceiling $1.105\times$; accuracy 16.5\%}
\spork{} & 36.2 & 37.5 & 2.83 [2.04, 3.69] & 1.0100 [0.9509, 1.0552] \\
SA & 10.6 & 9.6 & 5.49 [4.25, 6.97] & 1.0065 [0.9956, 1.0183] \\
\addlinespace[2pt]
\rowcolor{swWide!10}\textbf{\swan{}} & 72.9 & 67.2 & -- & 1.0595 [1.0416, 1.0834] \\
\blockhead{Qwen3-4B}{11 paired \texttt{visit} and 78 \texttt{search} calls; $s={}$11.21\%, ceiling $1.126\times$; accuracy 6.8\%}
\spork{} & 28.1 & 19.5 & 3.03 [2.13, 4.07] & 1.0189 [1.0014, 1.0364] \\
SA & 13.5 & 5.4 & 4.60 [3.35, 6.02] & 1.0002 [0.9865, 1.0146] \\
\addlinespace[2pt]
\rowcolor{swWide!10}\textbf{\swan{}} & 76.4 & 46.5 & -- & 1.0578 [1.0419, 1.0769] \\
\bottomrule
\end{tabular}
\caption{Full results with Qwen3-8B and Qwen3-4B; SWAN gain measures the additional tool time hidden over each baseline, in percentage points of serial episode time. Higher is better; positive values favor SWAN.}
\label{tab:full}
\end{table*}

\Cref{tab:full} gives both model sizes with their intervals and \swan{}'s lead in hidden time over each method, and \cref{tab:stack} applies \swan{}'s design to SA's candidates.
Speedups are serial over method episode time on whole episodes identical to serial.
The task score is identical across methods, since identical transcripts end in identical answers, and is printed once per block.
Thinking lengths below are medians over serial turns that call a slow tool; call counts are means per serial episode.
\begin{table}[t]
\centering\footnotesize
\setlength{\tabcolsep}{3.5pt}
\newcommand{\stackhead}[1]{\addlinespace[1pt]\multicolumn{4}{l}{\textit{#1}} \\}
\begin{tabular}{lccc}
\toprule
Method & Hit (\%) & $f$ (\%) & $\Delta$ hidden (pts) \\
\midrule
\stackhead{SWE-bench Verified}
SA & 20.5 & 16.5 & -- \\
\rowcolor{swWide!10}SA\,+\,\swan{} & 59.3 & 52.4 & 1.38 [1.20, 1.58] \\
\stackhead{BIRD-Bigscale}
SA & 3.4 & 0.9 & -- \\
\rowcolor{swWide!10}SA\,+\,\swan{} & 14.7 & 4.6 & 0.18 [0.03, 0.40] \\
\stackhead{GAIA-Text-103}
SA & 10.6 & 9.6 & -- \\
\rowcolor{swWide!10}SA\,+\,\swan{} & 21.6 & 19.5 & 0.94 [0.56, 1.36] \\
\bottomrule
\end{tabular}
\caption{\swan{}'s width rule and containment applied to the candidates of Speculative Actions, with Qwen3-8B. $\Delta$ is SA\,+\,\swan{}'s hidden slow-tool time minus SA's on the same paired calls, in points of serial episode time.}
\label{tab:stack}
\end{table}

\paragraph{SWE-bench Verified.}
Test execution is 97.4\% of serial tool time.
Iterative debugging involves repeated test execution, where previously executed tests provide context specs and wider prefetched test regions can serve narrower subsequent test calls through containment.
\swan{} serves 94.9\% of the paired runs, 526 of its 610 serves from context pools, 482 of those dispatched in an earlier turn.
Before a slow call, Qwen3-8B and Qwen3-4B think for 968 and 686 tokens, respectively.
The smaller model runs the tests less often, 0.63 times per episode against 1.32, so tests take 1.94\% of its episode against 3.26\%, and \swan{} still serves 90.8\% of the paired test runs.

\paragraph{BIRD-Bigscale.}
The slowest queries scan tables of millions of rows, and the cost gate keeps their entries within the row budget: it narrows the rung on 58\% of query dispatches and falls back to the spec itself on 47\%.
\swan{} serves 97.3\% of the schema-tool calls, which the context specs anticipate.
Qwen3-8B and Qwen3-4B think for 546 and 820 tokens before a slow call and make 1.23 and 0.81 slow-tool calls per episode, respectively.
With Qwen3-4B, queries take 6.98\% of episode time against 5.33\%; context specs serve 95.7\% of schema-tool calls.

\paragraph{GAIA-Text-103.}
\swan{} serves every paired \texttt{visit} call, whose pages sit in the top results of the last search, and 63.8\% of the 149 \texttt{search} calls, which its probes predict verbatim.
Qwen3-8B and Qwen3-4B think for 1{,}201 and 835 tokens before a slow call and make 1.93 and 0.86 slow-tool calls per episode, respectively.
Tools take a larger share of the smaller model's episode, 11.21\% against 9.53\%, and \swan{} reaches nearly the same speedup as with Qwen3-8B: it serves as many calls, 76.4\% against 72.9\%, and hides 46.5\% of the tool time against 67.2\%, since a served call still waits for any part of its entry not yet built.

\section{Cost, Liveness and Losslessness}
\label{app:cost}
\begin{table*}[t]
\centering\footnotesize
\setlength{\tabcolsep}{4pt}
\newcommand{\costheadfilled}[2]{\addlinespace[2pt]\multicolumn{8}{@{}l}{\textit{#1}; an exact within-episode cache would save #2\% of serial tool time} \\}
\begin{tabular}{@{}lccccccc@{}}
\toprule
& \shortstack{Dispatches\\per turn} & \shortstack{Probe tok.\\per turn} & \shortstack{Speculator\\tok.\ per turn} & \shortstack{Pool\\cost} & \shortstack{Losing races\\(n, s)} & \shortstack{Contention\\(n, s)} & \shortstack{GPU-s\\per ep.} \\
\midrule
\costheadfilled{SWE-bench Verified}{4.21}
Serial & 0 & 0 & 0 & 0 & -- & -- & 668 \\
\spork{} & 1.29 & 85.0 & 0 & 2.35$\times$ & 0 (0.0\,s) & 24 (88.6\,s) & 652 \\
SA & 2.46 & 645.4 & 54.5 & 4.52$\times$ & 1 (10.3\,s) & 34 (585.5\,s) & 671 \\
\swan{} & 4.44 & 170.8 & 0 & 5.82$\times$ & 6 (245.2\,s) & 9 (87.0\,s) & 652 \\
\costheadfilled{BIRD-Bigscale}{2.04}
Serial & 0 & 0 & 0 & 0 & -- & -- & 121 \\
\spork{} & 1.25 & 39.5 & 0 & 1.99$\times$ & 0 (0.0\,s) & 0 (0.0\,s) & 120 \\
SA & 2.32 & 484.4 & 54.5 & 2.24$\times$ & 0 (0.0\,s) & 3 (4.5\,s) & 129 \\
\swan{} & 2.98 & 95.4 & 0 & 4.36$\times$ & 2 (6.9\,s) & 1 (1.1\,s) & 120 \\
\costheadfilled{GAIA-Text-103}{3.02}
Serial & 0 & 0 & 0 & 0 & -- & -- & 213 \\
\spork{} & 0.89 & 59 & 0 & 1.29$\times$ & 0 (0.0\,s) & 39 (764.5\,s) & 211 \\
SA & 2.67 & 701 & 51 & 4.37$\times$ & 0 (0.0\,s) & 60 (383.2\,s) & 212 \\
\swan{} & 4.51 & 147 & 0 & 9.18$\times$ & 0 (0.0\,s) & 32 (175.5\,s) & 201 \\
\bottomrule
\end{tabular}
\caption{Cost and liveness with Qwen3-8B, measured on an A100.}
\label{tab:cost}
\end{table*}

\begin{table}[t]
\centering\footnotesize
\setlength{\tabcolsep}{3pt}
\newcommand{\losshead}[1]{\addlinespace[2pt]\multicolumn{5}{@{}l}{\textit{#1}} \\}
\begin{tabular}{@{}lcc>{\centering\arraybackslash}p{2.3cm}c@{}}
\toprule
Method & Served & Identical & Differs only in output the call does not determine & Lost \\
\midrule
\losshead{SWE-bench Verified}
\spork{} & 905 & 904 & 1 & 0 \\
SA & 410 & 408 & 2 & 0 \\
SA\,+\,\swan{} & 1{,}351 & 1{,}350 & 1 & 0 \\
\swan{} & 2{,}361 & 2{,}359 & 2 & 0 \\
\losshead{BIRD-Bigscale}
\spork{} & 558 & 558 & 0 & 0 \\
SA & 188 & 188 & 0 & 0 \\
SA\,+\,\swan{} & 358 & 357 & 1 & 0 \\
\swan{} & 812 & 809 & 3 & 0 \\
\losshead{GAIA-Text-103}
\spork{} & 72 & 72 & 0 & 0 \\
SA & 21 & 21 & 0 & 0 \\
SA\,+\,\swan{} & 43 & 43 & 0 & 0 \\
\swan{} & 145 & 145 & 0 & 0 \\
\bottomrule
\end{tabular}
\caption{Losslessness audit with Qwen3-8B: every served observation re-executed on its own state and compared with the one served.}
\label{tab:lossless}
\end{table}

\paragraph{Cost and Liveness.}
In \cref{tab:cost}, dispatches count pool entries built per agent turn.
Probe tokens are decoded beside the main stream by the actor, and for SA they are its three candidates; speculator tokens are SA's guesses of observations, decoded by Qwen3-1.7B.
Pool cost counts every fetch made for a pool once, in tool time, over the serial run's tool time.
A losing race is a served call that waited longer than a serial execution would have, and contention is a real call delayed by a prefetch on the same backend; both are given as a count and the total seconds lost.
A served call in a losing race has $W_c>T_c$; it hides nothing under \cref{eq:hidden} (the $\max$ clips it to zero), and the time it lost is reported here.
The header line of each block gives the tool time that an exact cache of repeated calls within an episode would have saved serial, the saving available without speculation.
\swan{} spends 5.82$\times$ the serial test time on pools on SWE-bench Verified, against 2.35$\times$ for \spork{}; this work runs on CPU cores beside the agent, off its critical path, and every end-to-end speedup includes any contention it causes, because wall clocks are measured with active pools.
\looseness=-1

\paragraph{Losslessness.}
\Cref{tab:lossless} audits every pool-served observation
by re-executing its call on the same environment state.
Losslessness requires agreement on all outputs determined
by the call (\cref{prop:lossless}).
On SWE-bench Verified, we compare test outcomes and
deterministic report content.
On BIRD-Bigscale, SQL results are compared as multisets
unless the query specifies an order, respecting SQL
semantics for unspecified ordering and LIMIT ties.
On GAIA-Text-103, observations are compared against
the task's pinned web content.

\section{Additional Analyses}
\label{app:analyses}
\begin{table*}[t]
\centering\footnotesize
\setlength{\tabcolsep}{3pt}
\begin{tabular}{lcccccc}
\toprule
& \multicolumn{2}{c}{SWE-bench Verified} & \multicolumn{2}{c}{BIRD-Bigscale} & \multicolumn{2}{c}{GAIA-Text-103} \\
\cmidrule(lr){2-3}\cmidrule(lr){4-5}\cmidrule(lr){6-7}
Variant & $f$ (\%) & \shortstack{Adds (pts)\\{}[95\% CI]} & $f$ (\%) & \shortstack{Adds (pts)\\{}[95\% CI]} & $f$ (\%) & \shortstack{Adds (pts)\\{}[95\% CI]} \\
\midrule
\rowcolor{swWide!10}\swan{} & 85.7 & -- & 29.5 & -- & 64.3 & -- \\
\hspace{0.5em}$-$ context specs and wider rungs & 77.0 & $+$0.34 [0.21, 0.45] & 29.3 & $+$0.01 [$-$0.07, 0.11] & 63.8 & $+$0.05 [$-$0.40, 0.44] \\
\hspace{0.5em}$-$ context specs & 79.8 & $+$0.23 [0.11, 0.34] & 29.7 & $-$0.01 [$-$0.02, 0.01] & 62.5 & $+$0.16 [$-$0.10, 0.48] \\
\hspace{0.5em}$-$ cross-turn pools & 72.5 & $+$0.42 [0.29, 0.54] & 29.9 & $-$0.02 [$-$0.05, 0.03] & 60.9 & $+$0.31 [0.01, 0.66] \\
\hspace{0.5em}$-$ cost gate & 86.8 & $-$0.04 [$-$0.12, 0.02] & 10.5 & $+$0.92 [0.64, 1.23] & \multicolumn{2}{c}{$=$ \swan{}} \\
\bottomrule
\end{tabular}
\caption{Design ablations of \swan{} with Qwen3-8B. Each row removes one design choice: without context specs and wider rungs \swan{} fetches only the probes' verbatim specs, without cross-turn pools its entries serve only their own turn, and without the cost gate every dispatch fetches the widest rung. \emph{Adds} is \swan{}'s hidden slow-tool time minus the variant's on the same paired calls, in points of serial episode time.}
\label{tab:ablation-full}
\end{table*}

\paragraph{The Probe Grid.}
With the turn-start probe as its only probe, \swan{} hides 84.1\% of serial test time on SWE-bench Verified, since entries built in earlier turns carry most of its hidden time there (\cref{fig:issue}); the later grid points add 1.6 points (\cref{tab:grid}).
On GAIA-Text-103 they carry much more, 37.5\% against 67.2\% with the full grid, and on BIRD-Bigscale the full grid nearly triples the hidden share, 29.5\% against 10.4\%.
Without the turn-start probe the grid loses 3.4, 3.8 and 7.0 points on SWE-bench Verified, BIRD-Bigscale and GAIA-Text-103.
\looseness=-1
\begin{table}[t]
\centering\footnotesize
\setlength{\tabcolsep}{4pt}
\newcommand{\grhead}[1]{\addlinespace[2pt]\multicolumn{4}{@{}l}{\textit{#1}} \\}
\begin{tabular}{@{}>{\raggedright\arraybackslash}p{3.6cm}ccc@{}}
\toprule
Probe points & Hit (\%) & $f$ (\%) & \shortstack{Probes\\per turn} \\
\midrule
\grhead{SWE-bench Verified}
\swan{}'s full grid & 94.9 & 85.7 & 3.86 \\
Turn-start probe only & 91.9 & 84.1 & 1.00 \\
Grid without the\newline turn-start probe & 89.1 & 82.3 & 2.86 \\
\grhead{BIRD-Bigscale}
\swan{}'s full grid & 64.6 & 29.5 & 2.77 \\
Turn-start probe only & 27.8 & 10.4 & 1.00 \\
Grid without the\newline turn-start probe & 61.9 & 25.7 & 1.77 \\
\grhead{GAIA-Text-103}
\swan{}'s full grid & 72.9 & 67.2 & 4.05 \\
Turn-start probe only & 34.2 & 37.5 & 1.00 \\
Grid without the\newline turn-start probe & 68.8 & 60.2 & 3.05 \\
\bottomrule
\end{tabular}
\caption{The probe grid with Qwen3-8B. All rows keep context specs, widening and the cross-turn pool, differing only in probe timing; the two sub-grid rows are recomputed exactly from the logged probes, since probes never change the lockstep transcript.}
\label{tab:grid}
\end{table}

\subsection{Design Ablations}
\label{app:ablation}

\paragraph{Context Specs, Pooling, and Cost Gating.}
\cref{tab:ablation} isolates the contributions of
\swan{}'s design choices.
On SWE-bench Verified, context specs anticipate
repeated test runs during iterative debugging, increasing
hidden tool time from 79.8\% to 85.7\%.
Cross-turn pooling preserves prefetched results for
later calls, raising hidden share from 72.5\% to
85.7\% on SWE-bench Verified and from 60.9\% to
64.3\% on GAIA-Text-103.
Cost gating raises hidden share from 10.5\% to
29.5\% on BIRD-Bigscale while reducing pool work
from 21.73$\times$ to 5.82$\times$ serial tool time
on SWE-bench Verified.

\paragraph{Containment-Based Serving.}
We compare exact-match-only serving with containment-based serving while keeping the candidate stream, probe schedule, and pooling policy fixed.
Both configurations use Qwen3-8B on a single H200 GPU.
As shown in \cref{tab:containment}, containment improves the hit rate by 14.0 percentage points and hidden tool time by 12.4 percentage points on SWE-bench Verified.

\begin{table}[t]
\centering\footnotesize
\begin{tabular}{lcc}
\toprule
Serving strategy & Hit (\%) & Hidden (\%) \\
\midrule
Exact matching & 73.4 & 64.6 \\
\rowcolor{swWide!10}Containment & \textbf{87.4} & \textbf{77.0} \\
\bottomrule
\end{tabular}
\caption{Independent contribution of containment-based serving on SWE-bench Verified with Qwen3-8B. Both configurations use the same candidate stream, probe schedule, and pooling policy.}
\label{tab:containment}
\end{table}

\paragraph{Probe Timing.}
The probe-grid ablation shows the benefit of
speculating throughout the reasoning process.
Compared with turn-start probing alone, the full
grid increases hidden share from 10.4\% to 29.5\%
on BIRD-Bigscale and from 37.5\% to 67.2\% on
GAIA-Text-103.
The turn-start probe provides the longest lead time,
while subsequent probes exploit newly generated
reasoning to identify calls that earlier probes missed.
Together, they achieve the highest hidden share
across all three benchmarks.

\begin{figure*}[t]
\centering
\input{figures/fig_concurrency}%
\begin{minipage}[t]{0.48\textwidth}
\centering
\begin{tikzpicture}[font=\swConcFont]
\begin{axis}[swConc]
\swConcRef
\addplot[swWide, line width=0.9pt, mark=triangle*, mark size=2.1pt] coordinates {(0,1.06) (1,1.07) (2,1.05) (3,1.02) (4,1.00)};
\node[swConcVal, anchor=south east] at (axis cs:0,1.06) [yshift=2pt, xshift=3pt] {1.06};
\node[swConcVal, anchor=south] at (axis cs:1,1.07) [yshift=2pt] {1.07};
\node[swConcVal, anchor=south west] at (axis cs:2,1.05) [yshift=1pt] {1.05};
\node[swConcVal, anchor=south west] at (axis cs:3,1.02) [yshift=1pt] {1.02};
\node[swConcVal, anchor=south west] at (axis cs:4,1.00) [yshift=1pt] {1.00};
\end{axis}
\end{tikzpicture}\\[1pt]
{\small (a) Scaling tool-backend capacity (GAIA-Text-103).}
\end{minipage}\hfill
\begin{minipage}[t]{0.48\textwidth}
\centering
\begin{tikzpicture}[font=\swConcFont]
\begin{axis}[swConc]
\swConcRef
\addplot[swWide, line width=0.9pt, mark=square*, mark size=1.6pt] coordinates {(0,1.01) (1,1.03) (2,1.02) (3,1.02) (4,0.99)};
\node[swConcVal, anchor=south east] at (axis cs:0,1.01) [yshift=2pt, xshift=3pt] {1.01};
\node[swConcVal, anchor=south] at (axis cs:1,1.03) [yshift=2pt] {1.03};
\node[swConcVal, anchor=south] at (axis cs:2,1.02) [yshift=2pt] {1.02};
\node[swConcVal, anchor=south] at (axis cs:3,1.02) [yshift=2pt] {1.02};
\node[swConcVal, anchor=west] at (axis cs:4,0.99) [xshift=2pt] {0.99};
\end{axis}
\end{tikzpicture}\\[1pt]
{\small (b) Fixed tool-backend capacity (BIRD-Bigscale).}
\end{minipage}
\caption{End-to-end speedup of \swan{} under two concurrent workload settings: scaling web-backend capacity and fixed local compute resources. Both settings use Qwen3-8B on a single H200 GPU with 16 vCPUs. Speedups are measured against non-speculative tool execution at the same concurrency level.}
\label{fig:concurrent}
\end{figure*}

\subsection{Speculative-Decoding Projections}
\label{app:deploy}
On H200, we measure n-gram decoding speedups of $1.33\times$, $1.07\times$ and $1.26\times$ for Qwen3-8B at $T=0.6$ on SWE-bench Verified, BIRD-Bigscale and GAIA-Text-103, respectively.
We shorten the recorded decoding durations in each benchmark's serial and \swan{} runs by its measured factor, keeping transcripts and tool execution durations fixed, and recompute pool readiness, tool waits and end-to-end speedup.
These projections in \cref{fig:ceiling} give serial tool shares of 4.28\%, 5.67\% and 11.73\% and \swan{} speedups of $1.0323\times$, $1.0106\times$ and $1.0746\times$ on SWE-bench Verified, BIRD-Bigscale and GAIA-Text-103, respectively.
The corresponding 95\% intervals are [1.0288, 1.0358], [1.0063, 1.0152] and [1.0523, 1.1042].

\subsection{Speculative Decoding in Lockstep}
\label{app:sd}

We evaluate \swan{} with n-gram speculative decoding on GAIA-Text-103 using Qwen3-8B (20 draft tokens, matches of 2--20 tokens).
On the 92\% of tasks with identical trajectories, decoding is $1.72\times$ faster [1.66, 1.79], raising the serial tool share from 9.77\% to 15.91\%.
\swan{} hides 59.0\% of tool time and achieves a $1.091\times$ speedup [1.056, 1.136], compared with 65.4\% and $1.065\times$ [1.045, 1.089] without speculative decoding.

\looseness=-1
We disable speculative decoding in the main experiments, given 8\% of trajectory inconsistency. 
This is an evaluation constraint rather than a compatibility limitation.
Lossless speculative decoding preserves the target model's sampling distribution, while \swan{} preserves serial-equivalent tool observations.

\subsection{Qwen3-32B on GAIA-Text-103}
\label{app:gaia-32b}
With Qwen3-32B, \swan{} hides 88.9\% of tool time, against 65.4\% for \spork{} and 12.7\% for Speculative Actions, and leads on hit rate, speedup and saving (\cref{tab:gaia-32b}).

\begin{table}[htbp]
\centering\footnotesize
\setlength{\tabcolsep}{3pt}
\begin{tabular}{l cccc}
\toprule
Method & Hit & Hidden & \shortstack{Speedup\\($\times$)} & \shortstack{Saving\\(\%)} \\
\midrule
\rowcolor{black!7}Serial & \multicolumn{2}{c}{\footnotesize tool share 1.42\%} & \multicolumn{2}{c}{\footnotesize ceiling $1.0144\times$} \\
\spork{} & 46.1 & 65.4 & 1.007 & 57 \\
Speculative Actions & 10.8 & 12.7 & 0.997 & $<$0 \\
\rowcolor{swWide!10}\textbf{\swan{} (ours)} & \textbf{81.7} & \textbf{88.9} & \textbf{1.011} & \textbf{79} \\
\bottomrule
\end{tabular}
\caption{Qwen3-32B on GAIA-Text-103, in the format of \cref{tab:main}: every method is measured against serial in lockstep on an H200.}
\label{tab:gaia-32b}
\end{table}

\subsection{Performance under Concurrent Workloads}
\label{app:concurrent}
We evaluate \swan{} under two concurrent workload settings with different tool-backend resource scaling policies.
GAIA-Text-103 represents a setting where the number of web-backend slots scales with agent concurrency, while BIRD-Bigscale represents a setting where speculative and actual tool calls compete for fixed local CPU and memory resources.
In both settings, concurrent agents share a single inference engine running Qwen3-8B on an H200 GPU with 16 vCPUs.
Speedups are measured against non-speculative tool execution at the same concurrency level.

As shown in \cref{fig:concurrent}, \swan{} achieves greater speedups under moderate concurrency, suggesting that batching can better amortize speculation overhead.
\swan{} remains beneficial through 32 concurrent agents on both benchmarks and approaches break-even at 64.
This trend resembles that of speculative decoding under continuous batching, where the benefits of speculation diminish as shared resources approach saturation.

On BIRD-Bigscale, even at 64 concurrent agents, average CPU utilization increases from approximately 3 cores for serial tool execution to 8 cores for \swan{}, within the 16 available vCPUs and without noticeable degradation in SQL execution latency.
Despite the additional speculative queries, the local tool backend does not become saturated.

On GAIA-Text-103, high concurrency introduces both GPU contention and web-backend queuing.
Adapting speculation budgets to runtime resource availability is a direction for future work.

\end{document}